\documentclass[10pt,twocolumn,letterpaper]{article}

\usepackage[pagenumbers]{cvpr}

\newcommand{\latestedit}[1]{#1}

\usepackage{longtable}

\definecolor{cvprblue}{rgb}{0.21,0.49,0.74}
\usepackage[breaklinks,colorlinks,allcolors=cvprblue]{hyperref}

\hypersetup{
  pdftitle={Chain-of-Thought Helps Multimodal LLMs See Through Degraded Images},
  pdfauthor={Chaerin Kong and Nojun Kwak}
}

\title{Chain-of-Thought Helps Multimodal LLMs See Through Degraded Images}

\author{%
Chaerin Kong$^{1,2}$ \qquad Nojun Kwak$^{2,*}$\\[3pt]
{\normalsize $^{1}$Poolside AI \qquad $^{2}$Seoul National University}\\[2pt]
{\small\ttfamily \href{mailto:chaerin.k.kong@gmail.com}{chaerin.k.kong@gmail.com} \quad
\href{mailto:nojunk@snu.ac.kr}{nojunk@snu.ac.kr}}\\[1pt]
{\small $^{*}$Corresponding author}
}

\begin{document}
\maketitle
\begin{abstract}
Chain-of-thought (CoT) reasoning has advanced the problem-solving capabilities of large language models, yet its benefits for multimodal models remain mixed, particularly in visual spatial reasoning. In this work, we show that image quality is a key factor in understanding this discrepancy. Across five benchmarks, nine image degradation types, three severity levels and seven multimodal large language models, CoT better preserves accuracy than direct responses under image degradation, with gains that grow with severity. A paired-image analysis further shows that CoT increasingly preserves sensitivity to answer-changing visual differences under stronger degradation, supporting improved utilization of visual evidence. Further analysis of \latestedit{Gemma~3, Llama~3.2 and InternVL3} reveals differences in their reliance on reasoning traces and in the relationship between visual observation support and final-answer correctness. {We test this behavioral diagnosis through \emph{Observe-Align}, a minimal intervention targeting unsupported observations and reasoning--answer inconsistencies. Our analysis shows that the intervention increases supported observations and reduces misalignment between reasoning and the final answer. Our findings clarify when explicit reasoning helps with imperfect visual evidence and how its behavioral bottlenecks can be addressed.}
\end{abstract}

\suppressfloats[t]
\begin{figure}[t]
    \centering
    \includegraphics[width=\columnwidth]{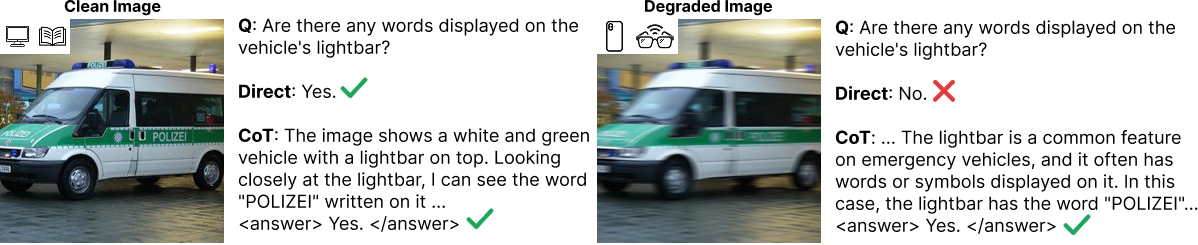}
    \caption{Visual question answering on clean and degraded images. The direct response becomes incorrect under blur, while CoT retains the correct answer through reasoning.}
    \label{fig:problem}
\end{figure}
    
\section{Introduction}
\label{sec:intro}

Chain-of-thought (CoT) reasoning improves language-model problem solving through intermediate steps~\cite{wei2022chain,team2025kimi,guo2025deepseek}, motivating its adoption in multimodal large language models (MLLMs)~\cite{zhang2023multimodal,bai2025qwen3,zhu2025internvl3}. Yet its visual benefits are less consistent~\cite{jin2026look}: in visual spatial reasoning (VSR), step-by-step reasoning can reduce accuracy~\cite{kancheti2026degrades,yang2024thinking}, raising questions about whether verbal reasoning helps models understand what they see.

Several explanations have been proposed for this discrepancy. A model may introduce hallucinated details as it elaborates on an image~\cite{kancheti2026degrades}, or its attention to the original visual input may weaken as the reasoning trace grows{~\cite{raghu2026blink}}. However, the conditions under which we evaluate visual reasoning also deserve attention. Existing benchmarks typically present clean images and ask questions about the objects and relationships they contain~\cite{tong2024eyes,tong2024cambrian,wu2023vstar,fu2024blink,ma2024threedsrbench}. When the relevant evidence is readily visible, an immediate answer may already be sufficient, leaving limited room for explicit reasoning to help. This raises a complementary question: \emph{does CoT become more useful when the visual evidence itself is difficult to interpret?}

We investigate this question through image degradation. Blur, noise, and poor illumination complicate the path from seeing an image to answering a question: a model must first make sense of imperfect evidence before drawing a conclusion~\cite{li2024rbench,qiu2025corruptions}. Explicit reasoning may help it identify informative cues, reconcile ambiguous observations, and compare plausible alternatives. Image degradation therefore offers a useful experimental lens for studying when reasoning contributes to visual understanding. It also reflects practical conditions encountered by multimodal assistants on smartphones, wearable devices, and other systems that process visual input captured in uncontrolled environments~\cite{yao2024minicpm,chu2023mobilevlm,hassabis2024gemini}.

To this end, we conduct an extensive study spanning five benchmarks---MMVP~\cite{tong2024eyes}, CVBench~\cite{tong2024cambrian}, V*Bench~\cite{wu2023vstar}, BLINK~\cite{fu2024blink}, and 3DSRBench~\cite{ma2024threedsrbench}---nine degradation types, three severity levels, and seven MLLMs. We compare CoT with direct responses in both absolute accuracy and accuracy preservation from clean to degraded inputs. The results reveal a consistent shift: \textbf{CoT becomes more valuable as image quality declines.} Despite mixed outcomes on clean images, CoT outperforms direct responses in 80\% of benchmark--degradation combinations and predominantly reduces the loss in accuracy caused by degradation. Its advantage grows with degradation severity and is particularly pronounced under motion blur, lens blur, and low illumination. Crucially, this robustness advantage also extends to MMVP's paired-image evaluation, where identical questions require different answers depending on the visual input. CoT's paired-accuracy advantage increases by 3.4 percentage points from low to high degradation severity, providing evidence that the improvement reflects better preservation of answer-relevant visual discrimination. The benefits also depend on the visual skill involved: recognition and spatial relation tasks benefit more than tasks requiring depth or distance estimation. These findings suggest that conclusions drawn from clean images alone can overlook an important strength of explicit visual reasoning.

To understand why models benefit differently, we examine Gemma~3, Llama~3.2 and InternVL3, including the models with the largest and smallest CoT preservation benefits on MMVP. Interventions on the reasoning trace and visual input reveal contrasting dependencies. Gemma~3 is more sensitive to factual changes in its reasoning text, whereas InternVL3 is more sensitive to masking image tokens during reasoning. An image-aware audit further shows that InternVL3 more frequently pairs visually supported observations with incorrect answers, despite producing more supported observations overall. Together, these analyses highlight two opportunities for improvement: grounding the reasoning process in relevant visual evidence and ensuring that the final answer faithfully reflects that reasoning.

We test this diagnosis with \textbf{Observe-Align}: Observe identifies relevant visual cues and separates observations from uncertainty; Align checks agreement between observations, conclusions and answer options. Component ablations and format-matching and generic-verification controls test whether these targeted instructions improve behavior and accuracy. The intervention addresses general reasoning bottlenecks, complementing CoT's degradation-dependent robustness.

Our contributions are threefold:
\begin{itemize}
    \item We systematically study CoT under image degradation, showing that its benefits for visual reasoning grow as image quality deteriorates and vary across visual tasks and degradation types.
    \item We analyze contrasting model behaviors through reasoning-trace interventions, image-token masking, and reasoning--answer agreement, identifying visual grounding and answer consistency as targets for improvement.
    \item {We test the diagnosis interventionally: a simple reasoning strategy targeting the identified failure modes improves observation support and answer consistency (Figure~\ref{fig:observation-alignment-transition}), while component and control experiments connect accuracy gains to these targeted instructions.}
\end{itemize}

We will release the evaluation protocol and code, including degradation configurations, inference prompts, and scoring and aggregation implementations.

\begin{table*}[t]
    \definecolor{positivecell}{RGB}{225,242,225}
    \centering
    \caption{CoT gain and Preservation (pp) across five benchmarks and nine degradation types, averaged across models and severity levels. The Clean column provides each row's reference. \protect\colorbox{positivecell}{Green} cells exceed that reference: the benchmark's clean CoT gain for CoT Gain rows, and zero for Preservation rows. Average summarizes degraded-image results, excluding Clean.}
    \label{tab:degradation-results}
    \begingroup
    \footnotesize
    \setlength{\tabcolsep}{0pt}
    \setlength{\fboxsep}{0pt}
    \newcommand{\resultcell}[1]{\makebox[0.077\textwidth][c]{\strut #1}}
    \newcommand{\positivecell}[1]{\colorbox{positivecell}{\resultcell{#1}}}
    \newcommand{\referencecell}[1]{\resultcell{#1}}
    \newcommand{\columnheading}[1]{\resultcell{\scriptsize\bfseries\shortstack{#1}}}
    \setlength{\arrayrulewidth}{0.3pt}
    \begin{tabular}{@{}lc|@{\hspace{3pt}}*{10}{c}@{}}
        \toprule
        \makebox[0.14\textwidth][l]{\scriptsize\bfseries\shortstack[l]{Benchmark /\\Metric}} & \columnheading{Clean} & \columnheading{Gaussian\\noise} & \columnheading{Motion\\blur} & \columnheading{Lens\\blur} & \columnheading{Dark} & \columnheading{Dirty\\lens} & \columnheading{Scan\\lines} & \columnheading{Turbulence} & \columnheading{Saturation} & \columnheading{JPEG} & \columnheading{Average} \\
        \midrule
        \textbf{\textit{MMVP}} & \referencecell{} & \multicolumn{10}{c}{} \\
        CoT Gain & \referencecell{-2.95} & \positivecell{-0.35} & \positivecell{0.00} & \positivecell{1.03} & \positivecell{-1.08} & \positivecell{-1.98} & \positivecell{-0.90} & \positivecell{-1.19} & \positivecell{-2.71} & \positivecell{-1.25} & \positivecell{-0.94} \\
        Preservation & \referencecell{0.00} & \positivecell{2.60} & \positivecell{2.95} & \positivecell{3.98} & \positivecell{1.87} & \positivecell{0.97} & \positivecell{2.05} & \positivecell{1.76} & \positivecell{0.24} & \positivecell{1.70} & \positivecell{2.01} \\
        \midrule
        \textbf{\textit{BLINK}} & \referencecell{} & \multicolumn{10}{c}{} \\
        CoT Gain & \referencecell{2.04} & \positivecell{3.33} & \positivecell{3.56} & \positivecell{4.85} & \positivecell{3.22} & \positivecell{3.02} & \positivecell{2.34} & \positivecell{3.97} & \positivecell{3.33} & \positivecell{3.13} & \positivecell{3.42} \\
        Preservation & \referencecell{0.00} & \positivecell{1.29} & \positivecell{1.52} & \positivecell{2.81} & \positivecell{1.18} & \positivecell{0.98} & \positivecell{0.29} & \positivecell{1.93} & \positivecell{1.29} & \positivecell{1.09} & \positivecell{1.38} \\
        \midrule
        \textbf{\textit{CVBench}} & \referencecell{} & \multicolumn{10}{c}{} \\
        CoT Gain & \referencecell{1.94} & \positivecell{3.98} & \positivecell{5.37} & \positivecell{5.94} & \positivecell{5.03} & \positivecell{3.62} & \positivecell{4.01} & \positivecell{2.98} & \positivecell{4.08} & \positivecell{4.81} & \positivecell{4.43} \\
        Preservation & \referencecell{0.00} & \positivecell{2.04} & \positivecell{3.44} & \positivecell{4.00} & \positivecell{3.10} & \positivecell{1.68} & \positivecell{2.07} & \positivecell{1.04} & \positivecell{2.14} & \positivecell{2.87} & \positivecell{2.49} \\
        \midrule
        \textbf{\textit{3DSRBench}} & \referencecell{} & \multicolumn{10}{c}{} \\
        CoT Gain & \referencecell{-0.43} & \positivecell{2.98} & \positivecell{3.49} & \positivecell{4.25} & \positivecell{3.39} & \positivecell{3.94} & \positivecell{3.21} & \positivecell{3.16} & \positivecell{2.40} & \positivecell{2.57} & \positivecell{3.27} \\
        Preservation & \referencecell{0.00} & \positivecell{3.41} & \positivecell{3.92} & \positivecell{4.68} & \positivecell{3.82} & \positivecell{4.37} & \positivecell{3.64} & \positivecell{3.59} & \positivecell{2.83} & \positivecell{3.00} & \positivecell{3.69} \\
        \midrule
        \textbf{\textit{V*Bench}} & \referencecell{} & \multicolumn{10}{c}{} \\
        CoT Gain & \referencecell{-2.24} & \positivecell{2.04} & \positivecell{1.46} & \positivecell{-0.03} & \positivecell{1.84} & \positivecell{2.21} & \positivecell{2.07} & \positivecell{2.72} & \positivecell{1.36} & \positivecell{0.14} & \positivecell{1.53} \\
        Preservation & \referencecell{0.00} & \positivecell{4.29} & \positivecell{3.71} & \positivecell{2.21} & \positivecell{4.08} & \positivecell{4.46} & \positivecell{4.32} & \positivecell{4.97} & \positivecell{3.61} & \positivecell{2.38} & \positivecell{3.78} \\
        \bottomrule
    \end{tabular}
    \endgroup
\end{table*}

\section{Related Work}
\label{sec:related-work}

\subsection{Chain-of-Thought in Multimodal Models}
\label{sec:related-cot}

\latestedit{CoT improves language-model reasoning~\cite{wei2022chain} and extends to multimodal rationale generation, task decomposition and region-focused reasoning~\cite{zhang2023multimodal,zheng2023ddcot,shao2024visualcot}. Its visual benefits remain mixed, with spatial errors and weakened grounding during extended reasoning~\cite{yang2024thinking,kancheti2026degrades,raghu2026blink,liu2025morethinking}. Prior work examines vision--language representations, attention mechanisms, visual grounding and consistency between evidence, reasoning and answers~\cite{jang2023unifying,kong2023analyzing,kong2025differential,song2026visualfusion,lv2026spdfaith,zhang2025mmcot,wu2026grounded,liu2025ignorance,barrios2026crystal,yamaguchi2026red}. Related studies distinguish plausible explanations from faithful reasoning~\cite{turpin2023unfaithful,lyu2023faithful,jacovi2020faithfulness}, while self-feedback and verification offer task-dependent improvements~\cite{madaan2023selfrefine,huang2024selfcorrect,dhuliawala2024cove}.}

\subsection{Visual Spatial Reasoning and Robustness}
\label{sec:related-vsr}

\latestedit{MMVP, V*Bench, CV-Bench, BLINK and 3DSRBench cover complementary perceptual and spatial abilities~\cite{tong2024eyes,wu2023vstar,tong2024cambrian,fu2024blink,ma2024threedsrbench}, while large-scale spatial training strengthens these capabilities~\cite{cai2026spatial}. Paired and compositional evaluations probe sensitivity to visual differences and language shortcuts~\cite{goyal2017vqa,thrush2022winoground,hsieh2023sugarcrepe,guan2024hallusionbench}. Hallucination benchmarks and contrastive decoding further address unsupported visual content~\cite{li2023pope,wang2023amber,leng2024vcd}. Corruption benchmarks evaluate robustness across distortions and severities, including reasoning-mode comparisons~\cite{hendrycks2019corruptions,li2024rbench,qiu2025corruptions,saxena2026robustbench}; visual-crop CoT can also increase corruption sensitivity~\cite{xu2025visualcot}. We study how degradation changes text-based CoT's accuracy preservation, visual discrimination and behavioral dependencies, then test a targeted intervention.}

\section{CoT Helps Under Image Degradation}
\label{sec:degradation}

\subsection{Experimental Setup}
\label{sec:experimental-setup}

We compare direct responses and CoT on clean images and their degraded counterparts to examine how image quality affects the benefit of explicit reasoning. The study spans five benchmarks, nine degradation types, and seven MLLM configurations.

\begingroup
\renewcommand{\paragraph}[1]{\par\addvspace{0.2em}\noindent\textbf{#1}\hspace{0.5em}\ignorespaces}
\paragraph{Benchmarks and models.}
We evaluate MMVP~\cite{tong2024eyes}, CVBench~\cite{tong2024cambrian}, V*Bench~\cite{wu2023vstar}, BLINK~\cite{fu2024blink}, and 3DSRBench~\cite{ma2024threedsrbench}. Together, these benchmarks cover visual recognition, counting, spatial relations, depth and distance estimation, and viewpoint understanding. Our model suite comprises Gemma~3 12B-IT~\cite{googleGemma3ModelCard}, InternVL3-8B~\cite{zhu2025internvl3}, Llama~3.2 11B Vision Instruct~\cite{metaLlama32VisionModelCard}, LLaVA-v1.6-Mistral-7B~\cite{llava16MistralModelCard}, Molmo-7B-D-0924~\cite{allenaiMolmoModelCard}, and Qwen3-VL-8B-Instruct and Qwen3-VL-8B-Thinking~\cite{bai2025qwen3}. We evaluate the two Qwen3-VL variants as separate models.

\paragraph{Image degradations.}
We consider dark illumination, dirty lens, Gaussian noise, JPEG compression, lens blur, motion blur, HSV saturation changes, scan lines, and turbulence. For each degradation, we use three progressively stronger severity levels. We retain the original images as the clean reference and evaluate the corresponding questions under each image condition. Full degradation parameters and visual examples are provided in the appendix.

\paragraph{Inference settings.}
In the direct-response condition, the model is prompted to provide its answer directly. In the CoT condition, it is prompted to reason before answering, with a reasoning budget of 1,024 tokens for all models except Qwen3-VL-8B-Thinking, which receives 8,192 tokens. Once this budget is exhausted, we force final-answer generation with a limit of 64 tokens. Complete prompts and implementation details are provided in the appendix.

\begin{table*}[t]
    \centering
    \caption{CoT gain and Preservation (pp) at three severity levels. Within each numeric column, darker shading indicates a larger value.}
    \label{tab:severity-results}
    \begingroup
    \footnotesize
    \setlength{\tabcolsep}{0pt}
    \setlength{\fboxsep}{0pt}
    \definecolor{severitysage}{RGB}{70,175,70}
    \newcommand{\severityvalue}[3]{\colorbox{#1!#2!white}{\makebox[0.073\textwidth][c]{\strut #3}}}
    \resizebox{\textwidth}{!}{%
    \begin{tabular}{@{}c*{12}{c}@{}}
        \toprule
        & \multicolumn{2}{c}{\textbf{MMVP}} & \multicolumn{2}{c}{\textbf{BLINK}} & \multicolumn{2}{c}{\textbf{CVBench}} & \multicolumn{2}{c}{\textbf{V*Bench}} & \multicolumn{2}{c}{\textbf{3DSRBench}}  & \multicolumn{2}{c}{\textbf{Average}} \\
        \cmidrule(lr){2-3}\cmidrule(lr){4-5}\cmidrule(lr){6-7}\cmidrule(lr){8-9}\cmidrule(lr){10-11}\cmidrule(lr){12-13}
        \makebox[0.124\textwidth][c]{\textbf{Severity level}} & {\scriptsize\textbf{CoT Gain}} & {\scriptsize\textbf{Preservation}} & {\scriptsize\textbf{CoT Gain}} & {\scriptsize\textbf{Preservation}} & {\scriptsize\textbf{CoT Gain}} & {\scriptsize\textbf{Preservation}} & {\scriptsize\textbf{CoT Gain}} & {\scriptsize\textbf{Preservation}} & {\scriptsize\textbf{CoT Gain}} & {\scriptsize\textbf{Preservation}}  & {\scriptsize\textbf{CoT Gain}} & {\scriptsize\textbf{Preservation}} \\
        \midrule
        1.0 & \severityvalue{severitysage}{10.08}{-1.98} & \severityvalue{severitysage}{10.08}{0.97} & \severityvalue{severitysage}{10.08}{3.08} & \severityvalue{severitysage}{10.08}{1.04} & \severityvalue{severitysage}{10.08}{4.17} & \severityvalue{severitysage}{10.08}{2.23} & \severityvalue{severitysage}{10.08}{1.30} & \severityvalue{severitysage}{10.08}{3.55} & \severityvalue{severitysage}{22.68}{3.18} & \severityvalue{severitysage}{22.68}{3.61}  & \severityvalue{severitysage}{10.08}{1.95} & \severityvalue{severitysage}{10.08}{2.28} \\
        2.0 & \severityvalue{severitysage}{22.68}{-0.78} & \severityvalue{severitysage}{22.68}{2.17} & \severityvalue{severitysage}{22.68}{3.31} & \severityvalue{severitysage}{22.68}{1.27} & \severityvalue{severitysage}{22.68}{4.43} & \severityvalue{severitysage}{22.68}{2.49} & \severityvalue{severitysage}{22.68}{1.58} & \severityvalue{severitysage}{22.68}{3.82} & \severityvalue{severitysage}{10.08}{3.11} & \severityvalue{severitysage}{10.08}{3.54}  & \severityvalue{severitysage}{22.68}{2.33} & \severityvalue{severitysage}{22.68}{2.66} \\
        3.0 & \severityvalue{severitysage}{37.8}{-0.05} & \severityvalue{severitysage}{37.8}{2.90} & \severityvalue{severitysage}{37.8}{3.86} & \severityvalue{severitysage}{37.8}{1.82} & \severityvalue{severitysage}{37.8}{4.68} & \severityvalue{severitysage}{37.8}{2.74} & \severityvalue{severitysage}{37.8}{1.72} & \severityvalue{severitysage}{37.8}{3.97} & \severityvalue{severitysage}{37.8}{3.50} & \severityvalue{severitysage}{37.8}{3.93}  & \severityvalue{severitysage}{37.8}{2.74} & \severityvalue{severitysage}{37.8}{3.07} \\
        \bottomrule
    \end{tabular}%
    }
    \endgroup
\end{table*}

\paragraph{Evaluation metrics.}
Let $A_m(c)$ denote accuracy under image condition $c$ for response strategy $m\in\{\mathrm{direct},\mathrm{CoT}\}$, and let $c=0$ denote the clean condition. For a fixed model and benchmark, we define \emph{CoT gain} as
\begin{equation}
    G(c) = A_{\mathrm{CoT}}(c) - A_{\mathrm{direct}}(c).
    \label{eq:cot-gain}
\end{equation}
Positive values indicate that CoT achieves higher accuracy than direct responses. To measure robustness relative to clean performance, we first define the accuracy drop for each strategy:
\begin{equation}
    D_m(c) = A_m(0) - A_m(c).
    \label{eq:accuracy-drop}
\end{equation}
A smaller drop indicates better accuracy preservation. We then define \emph{Preservation} as CoT's advantage in reducing this drop:
\begin{equation}
    \begin{aligned}
        P(c) &= D_{\mathrm{direct}}(c) - D_{\mathrm{CoT}}(c) \\
             &= G(c) - G(0).
    \end{aligned}
    \label{eq:preservation}
\end{equation}
Thus, $P(c)>0$ means that CoT better preserves accuracy under degradation, even if its absolute accuracy remains below that of direct responses. We report both metrics in percentage points when accuracy is expressed as a percentage.
\paragraph{Statistical uncertainty.}
We report paired 95\% bootstrap confidence intervals, clustering linked questions and all model/condition outputs by original image \latestedit{(10,000 replicates for primary analyses; 5,000 for chance-normalized retention)}. Models are held fixed. Appendix~\ref{sec:appendix-statistics} gives the estimator, limited Holm-adjusted tests, and detailed intervals for Tables~\ref{tab:degradation-results} and~\ref{tab:severity-results}.


\par
\endgroup

\subsection{Overall Performance}
\label{sec:overall-performance}

Table~\ref{tab:degradation-results} summarizes CoT gain and Preservation, averaged across models and severity levels. Appendix~\ref{sec:answer-behavior} reports chance levels, answer-letter distributions, and paired Direct-to-CoT outcome transitions. On clean images, CoT outperforms direct responses on two of the five benchmarks, BLINK and CVBench. CoT outperforms Direct in 36 of 45 benchmark--degradation combinations, with one tie. Its average gain on degraded images is positive for four of the five benchmarks: 4.4 percentage points (pp) on CVBench, 3.4 on BLINK, 3.3 on 3DSRBench, and 1.5 on V*Bench. MMVP shows an average gain of $-0.9$~pp, still substantially better than its clean-image gain of $-3.0$~pp.

The advantage is more consistent in accuracy preservation. Preservation is positive in all 45 benchmark--degradation combinations and positive on average for every benchmark, indicating that CoT reduces the accuracy loss caused by degradation in these aggregate comparisons. MMVP illustrates the distinction particularly clearly: although CoT generally remains less accurate than direct responses for both clean and degraded images, it better preserves accuracy under all nine degradation types, with an average Preservation of 2.01~pp. BLINK likewise shows positive Preservation across all degradation types. Across benchmarks, pooled Preservation is 2.67~pp (95\% CI [2.02, 3.31]). \latestedit{Positive Preservation extends across models, with a majority positive on average across degradation types (Appendix Table~\ref{tab:preservation-sign-counts}).} Chance-normalized retention likewise favors CoT on all five benchmarks, with an average advantage of 19.1 points (95\% CI [13.1, 29.1]), supporting the robustness result after accounting for chance performance (Appendix~\ref{sec:chance-normalized-retention}). Estimating the clean reference on disjoint image groups yields nearly identical average Preservation (2.68~pp), positive in all 2,000 random splits, supporting robustness to clean-reference composition (Appendix~\ref{sec:independent-clean-reference}).

\subsection{Effect of Degradation Severity}
\label{sec:severity}

Table~\ref{tab:severity-results} shows a consistent direction of change despite differences in magnitude across benchmarks. CoT gain and Preservation increase monotonically across the evaluated severity levels on four benchmarks; 3DSRBench has a small intermediate dip but also reaches its highest values at the strongest degradation. Giving each benchmark equal weight yields a monotonic pooled trend: Preservation rises from 2.28 to 2.66 to 3.07~pp from low to medium to high severity. The paired high-minus-low contrast is 0.79~pp (95\% CI [0.39, 1.19]); Appendix~\ref{sec:statistics-severity} reports this contrast, which cancels the shared clean reference. \latestedit{The per-model analysis confirms a positive severity trend for most models when averaged across benchmarks (Appendix Table~\ref{tab:per-model-severity-trend}).} This pattern suggests that explicit reasoning becomes more useful as visual evidence grows harder to interpret, helping models retain accuracy under increasingly degraded inputs.

\subsection{Does CoT Preserve Answer-Relevant Visual Discrimination?}
\label{sec:counterfactual-pairs}

\begin{figure}[t]
    \centering
    \includegraphics[width=\columnwidth]{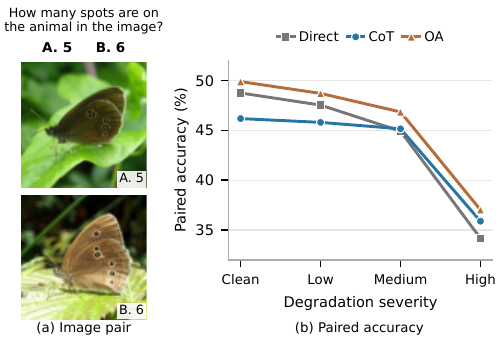}
    \caption{(a) MMVP images share a question and options but require different answers. (b) Paired accuracy on 150 natural MMVP image pairs, requiring both answers to be correct (independent random guessing: $25\%$). Curves average seven models; degraded points additionally average nine degradation types. OA denotes Observe-Align, introduced in Section~\ref{sec:observe-align}.}
    \label{fig:counterfactual-pairs}
\end{figure}

The preceding results show that CoT better preserves accuracy under image degradation. However, this improvement does not necessarily imply better utilization of visual evidence: models might instead rely on linguistic priors or \latestedit{answer-option preferences~\cite{pezeshkpour2024order}} when visual information becomes unreliable. To distinguish these explanations, we evaluate whether CoT preserves sensitivity to answer-changing visual differences using MMVP's natural image pairs.

Each pair $(I_a,I_b,q,\mathcal O)$ shares the same question $q$ and answer options $\mathcal O$, but requires different correct answers $y_a\neq y_b$. We define paired accuracy as
\begin{equation}
    A_{\mathrm{CF}} = \mathbb{E}\!\left[
    \mathbf{1}(\hat y_a=y_a)\,\mathbf{1}(\hat y_b=y_b)
    \right].
    \label{eq:counterfactual-accuracy}
\end{equation}
A model receives credit only when it correctly answers both images; giving the same answer to both earns no credit. Because each pair shares identical question wording and answer options but requires different correct answers, a model cannot succeed by consistently favoring the same answer based on linguistic priors alone. Paired accuracy therefore provides a more targeted measure of whether predictions remain sensitive to answer-relevant visual differences as image quality deteriorates.

Figure~\ref{fig:counterfactual-pairs} averages paired accuracy across seven models and nine degradation types. CoT's advantage over Direct rises from $-1.7$~pp at low severity to $+1.7$~pp at high severity, a paired high-minus-low contrast of $+3.4$~pp (95\% CI [$1.8$, $5.0$]). This supports improved preservation of answer-relevant visual discrimination as degradation strengthens. Observe-Align (OA), introduced in Section~\ref{sec:observe-align}, further raises degraded-image paired accuracy to $44.2\%$, versus $42.2\%$ for Direct and $42.3\%$ for CoT. Its gains are $2.0$~pp [$0.3$, $3.6$] and $1.9$~pp [$0.7$, $3.1$], respectively, using paired original-image cluster-bootstrap intervals.

CoT also better maintains distinct answers within image pairs as degradation strengthens (Appendix~\ref{sec:appendix-pair-answer-switch}), suggesting greater sensitivity to answer-relevant changes in visual content. \latestedit{A complementary blank-image control yields near-chance accuracy for both methods across all seven models, providing further evidence against language priors as the primary explanation (Appendix Table~\ref{tab:blank-image-accuracy}).} These results support visual evidence tracking as a source of reasoning's robustness: as degradation makes the paired images harder to distinguish, CoT better preserves answer-relevant discrimination, and Observe-Align further strengthens this ability.

\begin{figure}[t]
    \centering
    \includegraphics[width=0.85\columnwidth]{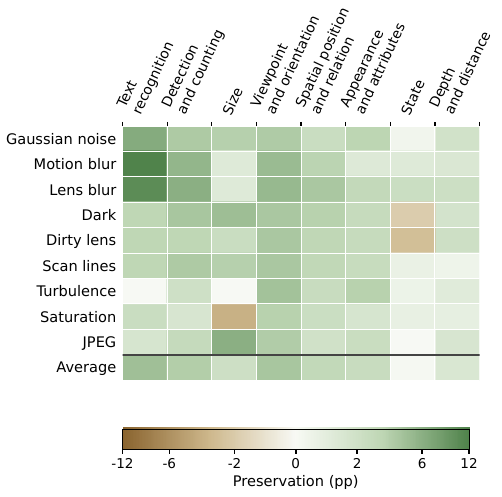}
    \caption{Task-level Preservation across nine degradation types. Positive values indicate that CoT reduces accuracy loss relative to direct responses. We use a nonlinear color scale to improve midrange contrast.}
    \label{fig:task-degradation-heatmaps}
\end{figure}

\begin{table}[t]
    \centering
    \caption{Image-token masking during controlled continuation. Values are accuracy changes relative to matched unmasked continuations (percentage points). Masking-position results use clean images, and severity results average across the three masking positions and nine degradation types.}
    \label{tab:image-masking-results}
    \begingroup
    \footnotesize
    \setlength{\tabcolsep}{0pt}
    \setlength{\fboxsep}{0pt}
    \definecolor{maskinggreen}{RGB}{70,175,70}
    \newcommand{\maskingvalue}[2]{\colorbox{maskinggreen!#1!white}{\makebox[0.125\columnwidth][c]{\strut #2}}}
    \renewcommand{\arraystretch}{1.08}
    \begin{tabular}{@{}l*{3}{c}@{\hspace{3pt}}*{3}{c}@{}}
        \toprule
        & \multicolumn{3}{c}{\textbf{Masking position}} & \multicolumn{3}{c}{\textbf{Severity level}} \\
        \cmidrule(lr){2-4}\cmidrule(lr){5-7}
        \makebox[\dimexpr0.25\columnwidth-3pt\relax][l]{\textbf{Model}} & 75\% & 50\% & 25\% & 1.0 & 2.0 & 3.0 \\
        \midrule
        Gemma 3 & \maskingvalue{10.08}{0.0} & \maskingvalue{22.68}{$-1.0$} & \maskingvalue{37.8}{$-3.7$} & \maskingvalue{37.8}{$-1.6$} & \maskingvalue{22.68}{$-0.5$} & \maskingvalue{10.08}{$-0.4$} \\
        Llama 3.2 & \maskingvalue{10.08}{$0.0$} & \maskingvalue{22.68}{$-1.3$} & \maskingvalue{37.8}{$-3.3$} & \maskingvalue{37.8}{$-1.5$} & \maskingvalue{22.68}{$-1.2$} & \maskingvalue{10.08}{$-0.7$} \\
        InternVL3 & \maskingvalue{10.08}{$\boldsymbol{-0.3}$} & \maskingvalue{22.68}{$\boldsymbol{-3.3}$} & \maskingvalue{37.8}{$\boldsymbol{-4.3}$} & \maskingvalue{37.8}{$\boldsymbol{-2.7}$} & \maskingvalue{22.68}{$\boldsymbol{-0.7}$} & \maskingvalue{10.08}{$\boldsymbol{-0.5}$} \\
        \bottomrule
    \end{tabular}
    \endgroup
\end{table}

\begin{table}[t]
    \centering
    \caption{Sensitivity to relevant factual reversals in reasoning traces. Values are accuracy changes relative to a fact-preserving wording-edit (paraphrase) control, $A_{\mathrm{reversal}}-A_{\mathrm{paraphrase}}$ (pp). Both edits target the same observation; Appendix~\ref{sec:appendix-trace-controls} reports all three arms.}
    \label{tab:fact-mutation-results}
    \begingroup
    \footnotesize
    \setlength{\tabcolsep}{0pt}
    \setlength{\fboxsep}{0pt}
    \definecolor{mutationgreen}{RGB}{70,175,70}
    \newcommand{\mutationvalue}[2]{\colorbox{mutationgreen!#1!white}{\makebox[0.1875\columnwidth][c]{\strut #2}}}
    \renewcommand{\arraystretch}{1.08}
    \scalebox{0.95}{%
    \begin{tabular}{@{}l*{4}{c}@{}}
        \toprule
        & \multicolumn{4}{c}{\textbf{Degradation severity}} \\
        \cmidrule(lr){2-5}
        \makebox[0.25\columnwidth][l]{\textbf{Model}} & \textbf{Clean} & \textbf{1.0} & \textbf{2.0} & \textbf{3.0} \\
        \midrule
        Gemma 3 & \mutationvalue{10.08}{$\boldsymbol{-11.8}$} & \mutationvalue{22.68}{$\boldsymbol{-12.1}$} & \mutationvalue{37.8}{$\boldsymbol{-12.8}$} & \mutationvalue{54}{$\boldsymbol{-14.7}$} \\
        Llama 3.2 & \mutationvalue{10.08}{$-8.7$} & \mutationvalue{22.68}{$-8.7$} & \mutationvalue{37.8}{$-9.1$} & \mutationvalue{54}{$-9.8$} \\
        InternVL3 & \mutationvalue{10.08}{$-3.3$} & \mutationvalue{22.68}{$-3.4$} & \mutationvalue{37.8}{$-3.8$} & \mutationvalue{54}{$-5.0$} \\
        \bottomrule
    \end{tabular}%
    }
    \endgroup
\end{table}

\begin{table}[!b]
    \centering
    \caption{Visual support of CoT observations and final-answer correctness on MMVP (\%). Observations are judged against clean reference images; percentages use inverse selection weights. Values are normalized within each model, excluding mixed and unverifiable observations. Bold entries mark off-diagonals.}
    \label{tab:observation-answer-results}
    \begingroup
    \scriptsize
    \setlength{\tabcolsep}{0pt}
    \renewcommand{\arraystretch}{1.12}
    \newcommand{\normcell}[1]{\makebox[0.125\columnwidth][c]{#1}}
    \begin{tabular}{@{}l*{6}{c}@{}}
    \toprule
    & \multicolumn{2}{c}{\textbf{Gemma3}} & \multicolumn{2}{c}{\textbf{Llama3.2}} & \multicolumn{2}{c}{\textbf{InternVL3}} \\
    \cmidrule(lr){2-3}\cmidrule(lr){4-5}\cmidrule(lr){6-7}
    \makebox[0.25\columnwidth][l]{\textbf{Observation}} & \normcell{Correct} & \normcell{Incorrect} & \normcell{Correct} & \normcell{Incorrect} & \normcell{Correct} & \normcell{Incorrect} \\
    \midrule
    F -- Faithful & 77.3 & \textbf{16.0} & 65.2 & \textbf{15.2} & 74.8 & \textbf{21.4} \\
    U -- Unfaithful & \textbf{2.3} & 4.4 & \textbf{6.1} & 13.6 & \textbf{2.4} & 1.4 \\
    \bottomrule
    \end{tabular}
    \endgroup
\end{table}

\begin{figure*}[t]
    \centering
    \includegraphics[width=\textwidth]{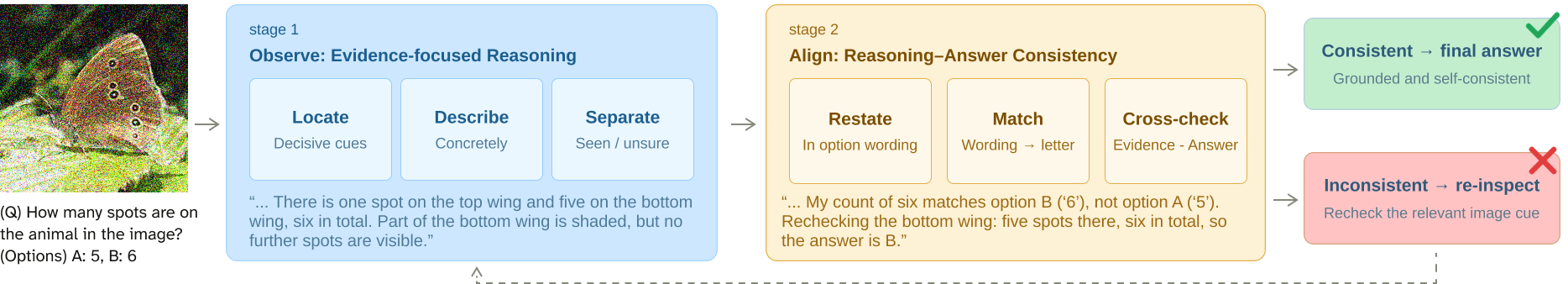}
    \caption{Overview of Observe-Align, a simple reasoning framework for robust visual reasoning. Observe identifies decisive visual cues, describes them explicitly, and separates observations from uncertainty. Align restates the conclusion in an option's wording, maps it to the corresponding answer letter, and checks consistency with the visual evidence. Inconsistencies trigger reinspection.}
    \label{fig:observe-align}
\end{figure*}

\subsection{Which Visual Tasks and Degradations Benefit?}
\label{sec:task-degradation}

Figure~\ref{fig:task-degradation-heatmaps} visualizes Preservation by visual task and degradation type. Text recognition has the largest average Preservation, followed by viewpoint and orientation, then detection and counting. Depth and distance estimation also has positive average Preservation, although its gain is smaller than those of recognition, viewpoint, and spatial-relation tasks.

The benefits are especially pronounced under common image-capture degradations, including motion blur, lens blur, and low illumination. Text recognition shows particularly large improvements under both forms of blur, while detection and counting also benefit substantially. These conditions are relevant to visual assistants using smartphone and wearable cameras, where motion, imperfect focus, and poor lighting can obscure useful evidence. Benefits are comparatively limited under saturation changes and JPEG, indicating that the effectiveness of CoT also depends on how the visual information is altered.


\section{Model Behavior Shapes CoT Effectiveness}
\label{sec:analysis}

We inspect three representative models---Gemma~3, Llama~3.2 and InternVL3---with Gemma~3 and InternVL3 exhibiting the largest and smallest CoT preservation on MMVP. We examine their reliance on visual input and reasoning traces, then analyze the relationship between visual observation support and final-answer correctness.

\subsection{Reliance on Reasoning Traces and Visual Input}
\label{sec:trace-visual-reliance}

\latestedit{Following intervention-based analyses of reasoning dependence~\cite{lanham2023faithfulness,liu2026visualfaithfulness}, we probe visual and textual reliance by masking image tokens during generation and modifying a relevant fact in the reasoning trace.}

For image-token masking, we interrupt access to image tokens after 25\%, 50\%, or 75\% of the reasoning trace and compare the subsequent answer with an unmasked continuation. Table~\ref{tab:image-masking-results} shows that earlier masking causes larger accuracy drops on clean images in all three models. InternVL3-8B is more sensitive at every masking position: masking halfway through the trace reduces its accuracy by 3.3~pp, compared with 1.3~pp for Llama~3.2 and 1.0~pp for Gemma~3 12B-IT. This indicates that InternVL3-8B continues to depend more heavily on visual input even after producing intermediate reasoning. The masking penalty gets smaller with increased severity for all three models, consistent with degraded images providing less useful information for subsequent reasoning.

For factual mutation, we use GPT-6-luna to construct two edits of the same question-relevant observation: a factual reversal and a fact-preserving wording edit (paraphrase). All other reasoning remains unchanged. We replay traces with clean and degraded images for 152 shared MMVP questions for Gemma~3 and InternVL3, and 161 eligible questions for Llama~3.2. Paraphrasing leaves accuracy essentially unchanged from the original trace (Appendix~\ref{sec:appendix-trace-controls}). Table~\ref{tab:fact-mutation-results} reports the factual reversal's accuracy change relative to this control. Gemma~3 is more sensitive: on clean images, its accuracy drops by 11.8~pp, compared with 3.3~pp for InternVL3. At the highest degradation level, the drops grow to 14.7 and 5.0~pp, respectively. Llama~3.2 shows intermediate sensitivity, consistent with its intermediate CoT preservation benefit. Answer generation is sensitive to the factual content of intermediate observations, with stronger effects under degradation.

Together, these interventions reveal contrasting sensitivities: Gemma~3 is more affected by altered factual content in its reasoning trace, whereas InternVL3 is more affected by interrupted image access. The stable paraphrase control connects the mutation effect to factual content rather than wording changes. This motivates grounding intermediate statements in relevant visual evidence, since errors in those statements become increasingly consequential when the image itself is difficult to interpret.

\subsection{From Visual Observations to Final Answers}
\label{sec:observation-answer}

We next examine the relationship between visual observation support and final-answer correctness. We use GPT-6-Luna to judge extracted observation statements against clean reference images, hiding the ground-truth answer and generated final answer from visual judges. The analysis uses 135 sampled degraded MMVP cases per model, with inverse selection weights; audit details are provided in Appendix~\ref{sec:observation-audit}. A blinded human spot-check of 60 traces covering 30 matched CoT/Observe-Align cases achieved 93.3\% agreement with the image-aware judge (Cohen\textquotesingle s $\kappa=0.846$; Appendix~\ref{sec:human-audit-validation}).

Table~\ref{tab:observation-answer-results} shows that faithful observations do not ensure correct answers across the three models. InternVL3, which benefits least from CoT under degradation on MMVP, shows the largest faithful/incorrect share (21.4\%). Off-diagonal frequency increases from Gemma~3 through Llama~3.2 to InternVL3, mirroring their decreasing Preservation benefits. This pattern suggests that translating observations into correct decisions may contribute to differences in CoT robustness.

\begin{table*}[t]
\centering
\caption{Behavioral intervention and controls. Accuracy (\%) on pooled degraded images across seven models on MMVP, BLINK and CVBench. Each degradation column averages all three severity levels; Average summarizes all 27 degraded conditions. \colorbox[RGB]{207,234,207}{Darker} and \colorbox[RGB]{239,248,239}{lighter} green mark the highest and second-highest scores, respectively, using values before display rounding.}
\label{tab:observe-align-results}
\begingroup
\footnotesize
\definecolor{evaluationgreen}{RGB}{70,175,70}
\setlength{\tabcolsep}{0pt}
\setlength{\fboxsep}{0pt}
\newcommand{\resultcell}[1]{\makebox[0.08\textwidth][c]{\strut #1}}
\newcommand{\bestcell}[1]{\colorbox{evaluationgreen!26.082!white}{\resultcell{#1}}}
\newcommand{\secondcell}[1]{\colorbox{evaluationgreen!8.568!white}{\resultcell{#1}}}
\begin{tabular}{@{}l*{10}{c}@{}}
\toprule
\makebox[0.18\textwidth][l]{\scriptsize\bfseries Method} & \resultcell{\scriptsize\bfseries\shortstack{Gaussian\\noise}} & \resultcell{\scriptsize\bfseries\shortstack{Motion\\blur}} & \resultcell{\scriptsize\bfseries\shortstack{Lens\\blur}} & \resultcell{\scriptsize\bfseries\shortstack{Dark}} & \resultcell{\scriptsize\bfseries\shortstack{Dirty\\lens}} & \resultcell{\scriptsize\bfseries\shortstack{Scan\\lines}} & \resultcell{\scriptsize\bfseries\shortstack{Turbulence}} & \resultcell{\scriptsize\bfseries\shortstack{Saturation}} & \resultcell{\scriptsize\bfseries\shortstack{JPEG}} & \resultcell{\scriptsize\bfseries\shortstack{Average}} \\
\midrule
\multicolumn{11}{@{}l@{}}{\makebox[0.18\textwidth][l]{\textbf{\textit{MMVP}}}{\scriptsize\itshape Chance: 50.0\%}} \\
Direct & \secondcell{68.3} & \resultcell{66.2} & \resultcell{64.7} & \secondcell{71.3} & \secondcell{71.6} & \resultcell{66.1} & \secondcell{68.3} & \secondcell{71.6} & \resultcell{67.7} & \secondcell{68.4} \\
CoT & \resultcell{67.9} & \resultcell{66.2} & \secondcell{65.7} & \resultcell{70.3} & \resultcell{69.7} & \resultcell{65.2} & \resultcell{67.1} & \resultcell{68.9} & \resultcell{66.4} & \resultcell{67.5} \\
Format matching & \resultcell{67.8} & \secondcell{66.5} & \resultcell{64.9} & \resultcell{70.6} & \resultcell{70.8} & \secondcell{66.8} & \resultcell{68.2} & \resultcell{70.8} & \secondcell{68.0} & \resultcell{68.3} \\
Generic verification & \resultcell{65.2} & \resultcell{65.0} & \resultcell{63.5} & \resultcell{67.6} & \resultcell{68.6} & \resultcell{64.2} & \resultcell{66.8} & \resultcell{68.6} & \resultcell{65.5} & \resultcell{66.1} \\
Observe-Align & \bestcell{68.4} & \bestcell{68.0} & \bestcell{66.1} & \bestcell{72.4} & \bestcell{72.8} & \bestcell{67.0} & \bestcell{70.1} & \bestcell{72.0} & \bestcell{68.9} & \bestcell{69.5} \\
\midrule
\multicolumn{11}{@{}l@{}}{\makebox[0.18\textwidth][l]{\textbf{\textit{BLINK}}}{\scriptsize\itshape Chance: 50.0\%}} \\
Direct & \resultcell{57.8} & \resultcell{52.1} & \resultcell{51.9} & \resultcell{58.7} & \resultcell{59.6} & \resultcell{58.0} & \resultcell{57.7} & \resultcell{59.3} & \resultcell{57.8} & \resultcell{57.0} \\
CoT & \resultcell{61.1} & \resultcell{55.6} & \secondcell{56.7} & \secondcell{61.9} & \resultcell{62.6} & \secondcell{60.3} & \secondcell{61.7} & \secondcell{62.7} & \resultcell{61.0} & \secondcell{60.4} \\
Format matching & \resultcell{60.8} & \secondcell{56.4} & \resultcell{54.6} & \resultcell{61.1} & \resultcell{62.7} & \resultcell{60.0} & \resultcell{60.9} & \resultcell{62.3} & \secondcell{61.6} & \resultcell{60.0} \\
Generic verification & \secondcell{61.4} & \resultcell{54.8} & \resultcell{54.4} & \resultcell{61.1} & \secondcell{62.7} & \resultcell{59.8} & \resultcell{61.4} & \resultcell{61.9} & \resultcell{61.2} & \resultcell{59.8} \\
Observe-Align & \bestcell{64.2} & \bestcell{57.1} & \bestcell{57.1} & \bestcell{64.2} & \bestcell{63.4} & \bestcell{62.7} & \bestcell{62.4} & \bestcell{64.0} & \bestcell{63.3} & \bestcell{62.1} \\
\midrule
\multicolumn{11}{@{}l@{}}{\makebox[0.18\textwidth][l]{\textbf{\textit{CVBench}}}{\scriptsize\itshape Chance: 43.1\%}} \\
Direct & \resultcell{66.1} & \resultcell{62.3} & \resultcell{59.1} & \resultcell{67.3} & \resultcell{67.6} & \resultcell{65.9} & \resultcell{66.0} & \resultcell{67.4} & \resultcell{65.4} & \resultcell{65.2} \\
CoT & \resultcell{70.1} & \secondcell{67.6} & \bestcell{65.1} & \bestcell{72.3} & \resultcell{71.3} & \resultcell{69.9} & \resultcell{68.9} & \resultcell{71.5} & \resultcell{70.2} & \resultcell{69.7} \\
Format matching & \resultcell{70.9} & \resultcell{66.5} & \resultcell{63.8} & \resultcell{71.5} & \secondcell{72.6} & \resultcell{69.8} & \resultcell{69.7} & \resultcell{71.7} & \bestcell{70.9} & \resultcell{69.7} \\
Generic verification & \secondcell{70.9} & \resultcell{67.0} & \resultcell{63.9} & \secondcell{72.1} & \bestcell{72.8} & \secondcell{70.4} & \secondcell{70.4} & \secondcell{71.9} & \resultcell{70.7} & \secondcell{70.0} \\
Observe-Align & \bestcell{71.2} & \bestcell{68.1} & \secondcell{64.0} & \resultcell{71.7} & \resultcell{72.3} & \bestcell{70.6} & \bestcell{70.5} & \bestcell{72.0} & \secondcell{70.8} & \bestcell{70.1} \\
\bottomrule
\end{tabular}
\endgroup
\end{table*}

\section{{A Minimal Behavioral Intervention}}
\label{sec:observe-align}

{Our analyses motivate two behavioral targets:} grounding textual reasoning in relevant visual evidence and aligning final answers with that reasoning. Trace mutation highlights the consequences of erroneous intermediate statements, while the observation--answer analysis shows that visually supported observations can still be followed by incorrect decisions. {\textbf{Observe-Align} tests whether explicitly targeting these bottlenecks improves reasoning and decisions (Figure~\ref{fig:observe-align}). We intentionally use two short instructions within a single generation pass. These target general failure modes across image qualities; their effect is distinct from the severity-dependent robustness advantage of conventional CoT.}

\subsection{Evidence-Focused Reasoning}
\label{sec:evidence-reasoning}

The \emph{Observe} stage directs reasoning toward the visual evidence needed to distinguish the answer options. The model first identifies the relevant object, region, or visual feature, then describes the visible evidence concretely while separating observations from uncertainty. This distinction is particularly useful for degraded images, where an ambiguous cue can otherwise become an unsupported factual assertion in the reasoning trace.

The model compares the evidence with the alternatives and selects the best-supported option. \latestedit{The same prompt is used across benchmarks, directing attention to visible evidence while keeping explanations brief.}

\subsection{Reasoning--Answer Consistency Verification}
\label{sec:answer-consistency}

The \emph{Align} stage checks the transition from the model's observations to its final answer. \latestedit{To make answer--symbol binding explicit~\cite{robinson2023mcqa,xue2024binding,wong2026binding}, the model states its conclusion in the selected option's wording and maps it to the corresponding letter.} It then checks agreement among four elements: the visual observations, the conclusion, the answer letter, and the option text. Expressing the conclusion in the option's own wording makes the mapping explicit and helps expose discrepancies between the reasoning and the selected response.

If a discrepancy is identified, the model is instructed to recheck the relevant image cue before finalizing its answer. This targeted reinspection connects the consistency check back to the visual evidence. The response ends with exactly one \texttt{<answer>} block containing the matching letter and copied option text, with no subsequent output. Observe-Align thus encourages both grounded evidence interpretation and a consistent final decision through a single inference sequence. The exact inference configuration, including the prompt, is provided in the appendix.

\section{{Testing the Behavioral Diagnosis}}
\label{sec:evaluation}

\subsection{{Do Targeted Instructions Change Behavior?}}
\label{sec:main-results}

{We first test whether the intervention changes the observation--answer behaviors identified in Section~\ref{sec:analysis}. We then examine its components and use format matching and generic verification as controls for whether targeting the diagnosed behaviors matters.}

\begin{figure}[t]
    \centering
    \includegraphics[width=\columnwidth]{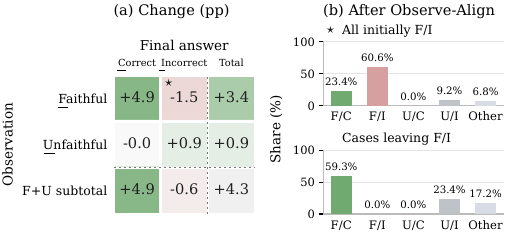}
    \caption{InternVL3-8B on degraded MMVP cases. (a) Observe-Align minus CoT (pp), using the full audit sample with inverse sampling weights; F+U is a subtotal. (b) Destinations of initially F/I cases: all cases (top) and those leaving F/I (bottom), normalized within each group. Other comprises mixed, unverifiable and absent observations. F/U denote faithful/unfaithful (supported/contradicted) observations; C/I: correct/incorrect answers.}
    \label{fig:observation-alignment-transition}
\end{figure}

Figure~\ref{fig:observation-alignment-transition} extends the image-aware analysis in Table~\ref{tab:observation-answer-results} to Observe-Align for InternVL3-8B. The weighted share of fully supported observations increases from 69.0\% under CoT to 72.4\% under Observe-Align, while off-diagonal cases decrease from 17.1\% to 15.6\%, alongside an overall accuracy gain of 0.7~pp on the audited subset. {Among the 39.4\% of initially faithful/incorrect (F/I) cases that leave this state under Observe-Align, the majority (59.3\%) reach the desired faithful/correct (F/C) quadrant, \latestedit{exceeding all other destinations combined (40.7\%)}.} Within this group, changes therefore more often repair the final decision while retaining supported observations than move errors to another observation category.
{Example images and paired reasoning traces are provided in Appendix~\ref{sec:appendix-sample-analysis} (Figure~\ref{fig:sample-analysis}).}

\subsection{{Do the Components and Controls Support the Diagnosis?}}
\label{sec:ablations}

\begin{figure}[t]
    \centering
    \includegraphics[width=0.70\columnwidth]{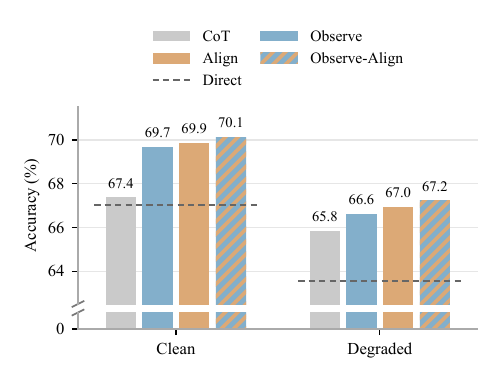}
    \caption{Average accuracy on clean and pooled degraded images, equally averaging MMVP, BLINK and CVBench and seven models. Degraded scores average all 27 conditions (nine degradation types at three severity levels). Dashed lines mark Direct accuracy; striped bars combine the colors of Observe and Align.}
    \label{fig:ablation-overall}
    \vspace{-6pt}
\end{figure}

We evaluate the two components on MMVP, BLINK, and CVBench, averaging all three severity levels, nine degradation types and seven models, with equal benchmark weights, matching Table~\ref{tab:observe-align-results}. Figure~\ref{fig:ablation-overall} shows that both Observe and Align independently improve on CoT, while combining them achieves the highest degraded-image accuracy. On pooled degraded inputs, Observe and Align raise average accuracy from 65.85\% to 66.61\% and 66.95\%, respectively, and Observe-Align reaches 67.23\%. \latestedit{Observe-Align\textquotesingle{}s gains extend to degraded inputs, where it achieves the highest accuracy among the component variants. Despite smaller gains under degradation, it retains this advantage even at the highest evaluated severity.}

{Table~\ref{tab:observe-align-results} compares the intervention with Direct, conventional CoT and two controls {on degraded MMVP, BLINK and CVBench inputs, averaged over seven models}. Format matching enforces the final option letter--text format without checking visual evidence; Generic verification asks the model to review its reasoning and answer without the targeted observation--answer check. We use three representative benchmarks to keep the computational cost manageable. Five-benchmark results are provided in Appendix~\ref{sec:statistics-degradations}. Appendix~\ref{sec:appendix-reasoning-comparisons} further shows that Observe-Align outperforms external baselines such as CCoT, CoVe (adapted) and RED under degradation despite its simplicity.}

{Observe-Align reaches 67.2\% average accuracy, compared with 65.8\% for CoT, 66.0\% for Format matching and 65.3\% for Generic verification. Thus, matching the output format or adding a generic check does not reproduce the overall benefit of targeting visual evidence and its connection to the answer. On MMVP, the intervention also reverses CoT\textquotesingle s ordering relative to Direct (67.5\% versus 68.4\%), reaching 69.5\%.}

\subsection{Cost Analysis}
\label{sec:cost-analysis}

\begin{table}[t]
    \centering
    \caption{Token length on clean and degraded images. Within each column, darker green indicates longer outputs.}
    \label{tab:cost-results}
    \begingroup
    \footnotesize
    \setlength{\tabcolsep}{0pt}
    \setlength{\fboxsep}{0pt}
    \definecolor{costgreen}{RGB}{70,175,70}
    \newcommand{\costvalue}[2]{\colorbox{costgreen!#1!white}{\costcell{#2}}}
    \renewcommand{\arraystretch}{1.08}
    \newcommand{\costcell}[1]{\makebox[\dimexpr0.18\columnwidth-0.75pt\relax][c]{\strut #1}}
    \scalebox{0.95}{%
    \begin{tabular}{@{}l*{2}{c}@{\hspace{3pt}}*{2}{c}@{}}
        \toprule
        & \multicolumn{2}{c}{\textbf{Clean}} & \multicolumn{2}{c}{\textbf{Degraded}} \\
        \cmidrule(lr){2-3}\cmidrule(lr){4-5}
        \makebox[0.28\columnwidth][l]{\textbf{Method}} & \costcell{\textbf{Median}} & \costcell{\textbf{Mean}} & \costcell{\textbf{Median}} & \costcell{\textbf{Mean}} \\
        \midrule
        CoT & \costvalue{17.388}{103.1} & \costvalue{0}{138.1} & \costvalue{26.082}{108.4} & \costvalue{8.694}{155.9} \\
        Observe & \costvalue{26.082}{105.4} & \costvalue{17.388}{147.1} & \costvalue{17.388}{107.8} & \costvalue{26.082}{172.2} \\
        Align & \costvalue{0}{88.9} & \costvalue{8.694}{143.5} & \costvalue{0}{92.3} & \costvalue{0}{133.7} \\
        Observe-Align & \costvalue{8.694}{102.8} & \costvalue{26.082}{153.1} & \costvalue{8.694}{104.7} & \costvalue{17.388}{166.1} \\
        \bottomrule
    \end{tabular}%
    }
    \endgroup
    \vspace{-12pt}
\end{table}

Table~\ref{tab:cost-results} compares generated token lengths across reasoning methods. Observe-Align incurs no additional overhead in median output length relative to CoT: its median is slightly lower on both clean images (102.8 versus 103.1 tokens) and degraded images (104.7 versus 108.4). Its higher mean suggests that the additional generation cost is concentrated in the long-response tail.

Median token lengths increase modestly from clean to degraded images for all four methods, with mean lengths also increasing except for Align. This trend is consistent with our motivating hypothesis that degradation introduces an additional interpretation step: models may need more reasoning to resolve ambiguous visual evidence before answering. Per-model results in the appendix show that Observe-Align's effect on output length varies across models, rather than uniformly lengthening reasoning.

\section{Conclusion}
\label{sec:conclusion}

Across five benchmarks and seven MLLMs, CoT better preserves accuracy as image degradation intensifies. Behavioral analyses identify model-dependent reliance on intermediate reasoning and gaps between supported observations and correct answers. Observe-Align targets these bottlenecks through evidence-focused reasoning and answer-consistency checks, improving observation support and accuracy. Together, these findings establish image quality as a key condition for understanding and improving multimodal CoT.

{
    \small
    \bibliographystyle{ieeenat_fullname}
    \bibliography{main}
}

\clearpage
\onecolumn
\setcounter{page}{1}
\renewcommand{\thepage}{S\arabic{page}}
\appendix
\begin{center}\Large\textbf{\thetitle}\\[0.5em]Supplementary Material\end{center}\vspace{1em}

\noindent This appendix provides evaluation protocols, implementation details and supplementary results.

\section{Benchmarks and Evaluation Protocol}
\label{sec:appendix-protocol}
The evaluation uses fixed input sets shared across methods, models and image conditions: 300 MMVP questions, 210 BLINK inputs, 280 CVBench questions, 834 3DSRBench variants and 140 V*Bench questions. Appendix~\ref{sec:statistics-protocol} records the corresponding original-image clusters and paired estimation procedure. 3DSRBench scores are computed per input variant.

Within each benchmark, accuracy first averages correctness over the selected inputs. Aggregate results give equal weight to the seven models. Each degraded average gives equal weight to the 27 conditions (nine degradation types at three levels); a degradation-specific score averages its three levels, and a severity-specific score averages the nine degradation types. Cross-benchmark summaries give equal weight to the included benchmarks. Task-group summaries give equal weight to their constituent native subtasks, using input-averaged accuracy within each subtask. Clean references use the same selected inputs.

The main evaluation covers all five benchmarks; the component ablation summarizes MMVP, BLINK and CVBench. The observation audit and controlled reasoning interventions use MMVP, with their scopes specified in Appendices~\ref{sec:observation-audit} and~\ref{sec:appendix-interventions}.

MMVP uses the complete 300-question release, retaining all 150 image pairs. CVBench uses the released 2D and 3D test sets, selecting 70 questions from each of Count, Relation, Depth and Distance. BLINK uses the labeled validation subsets Multi-view Reasoning, Relative Depth and Spatial Relation, with 70 inputs per task. V*Bench uses 70 questions from each of direct attributes and relative position. 3DSRBench uses the official circular/flip release, selecting complete base-question units within each of its 12 native task categories. These units retain their associated answer rotations and flipped variants.

Category-capped selection ranks identifiers by a SHA-256 hash with seed 20261009, without consulting model outputs. Categories with at most 70 inputs are retained in full; larger categories are capped at 70. For grouped 3DSRBench inputs, subset-sum packing selects the largest total up to the cap while retaining whole units, yielding 834 variants in total. The selected identifiers are fixed for all comparisons. MMVP's uncategorized questions remain in benchmark-wide scores.

\section{Image Degradations}
\label{sec:appendix-degradations}

\begin{figure}[p]
\centering
\includegraphics[width=\textwidth]{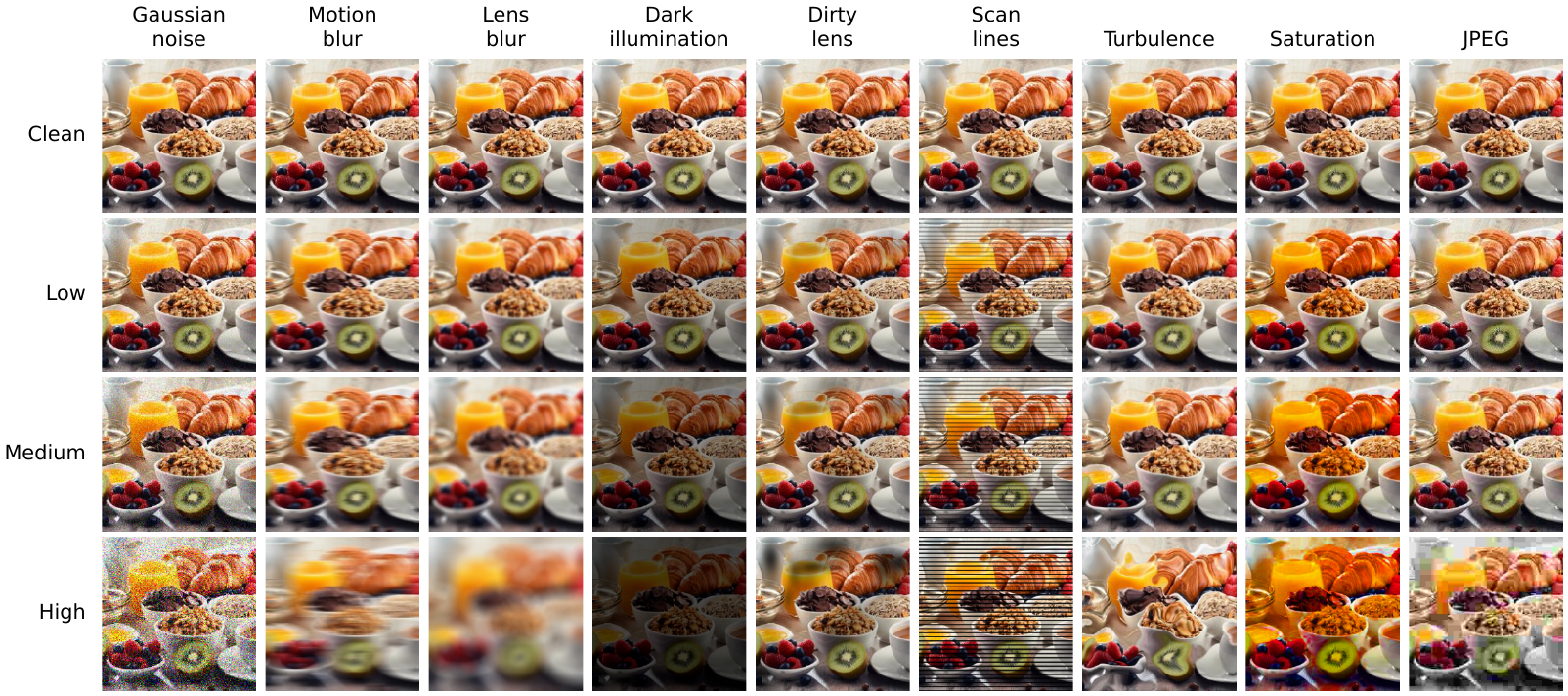}
\caption{Clean reference and low, medium and high degradations for one MMVP image. Columns show independently applied transformations; rows show severity.}
\label{fig:appendix-degradation-grid}
\end{figure}

Each degradation is applied independently to the original RGB image, at its native resolution, before the model's image processor. The output retains the original dimensions. Let $s=\min(H,W)$ denote the short image edge. Table~\ref{tab:degradation-parameters} gives the parameters for the low, medium and high conditions. Figure~\ref{fig:appendix-degradation-grid} illustrates all nine transformations using an MMVP image.

\textbf{Motion blur} convolves each row with a uniform horizontal kernel of length $k=\max(3,2\operatorname{round}(sv/2)+1)$, where $v$ is the tabulated ratio. \textbf{Lens blur} uses a normalized circular disk kernel with radius $r=\max(1,\operatorname{round}(sv))$. Both use reflected image borders. \textbf{Gaussian noise} adds independent zero-mean RGB noise in sRGB with standard deviation $\sigma$ on the 0--255 scale, followed by clipping and rounding.

\textbf{Dark illumination} converts sRGB to linear RGB, multiplies intensity by $2^{-e}$ for exposure reduction $e$, and converts back to sRGB. \textbf{Dirty lens} multiplies RGB intensities by $1-\alpha M$, where $M$ is a normalized sum of 18 elliptical Gaussian smudges. Centers are uniform over the image; horizontal and vertical scales are sampled uniformly from 0.025 to 0.13 of the corresponding image dimension. The mask is constructed on a $256\times256$ grid and bilinearly resized to the input.

\textbf{Scan lines} darken periodic horizontal bands by a factor $1-\alpha$. The period is $p=\max(4,\operatorname{round}(0.025s))$ pixels, and each band's width is $\max(1,\operatorname{round}(0.25p))$ pixels. \textbf{Turbulence} warps the image with two displacement fields: independent $12\times12$ Gaussian grids are bicubically resized, centered and normalized to RMS displacement $sv$ in each axis. RGB values are sampled bilinearly with reflected borders.

\textbf{Saturation} multiplies the HSV saturation channel by the tabulated factor and clips it to its valid range, retaining hue and value. \textbf{JPEG compression} encodes and decodes the image at the tabulated quality with 4:2:0 chroma subsampling. The decoded pixels are passed to the model without another lossy encoding.

Randomness is deterministic. A source-image seed is derived from its bytes and seed 20261008 using SHA-256, and a degradation-specific seed is derived from that seed and the degradation name. The same noise realization, smudge pattern or displacement field is reused across severity settings, with only its strength changed. Methods and models receive the same transformed inputs.

\begingroup\small\setlength{\tabcolsep}{6pt}
\begin{longtable}{llrrr}
\caption{Degradation parameter triplets in low/medium/high order. The formulas in Appendix~\ref{sec:appendix-degradations} convert ratios to pixels.}\label{tab:degradation-parameters}\\
\toprule Degradation & Parameter & Values\\\midrule\endfirsthead
\toprule Degradation & Parameter & Values\\\midrule\endhead
Gaussian noise & $\sigma$ (0--255) & 10 / 20 / 55\\
Motion blur & Kernel ratio $v$ & 0.02 / 0.04 / 0.12\\
Lens blur & Radius ratio $v$ & 0.009 / 0.018 / 0.06\\
Dark illumination & Exposure $e$ (stops) & 1 / 2 / 4\\
Dirty lens & Opacity $\alpha$ & 0.3 / 0.45 / 0.85\\
Horizontal scan lines & Opacity $\alpha$ & 0.3 / 0.45 / 0.85\\
Atmospheric turbulence & Displacement ratio $v$ & 0.003 / 0.006 / 0.024\\
HSV saturation & Saturation multiplier & 1.5 / 2 / 5\\
JPEG compression & JPEG quality & 50 / 30 / 5\\
\bottomrule\end{longtable}\endgroup
\clearpage
\section{Prompts, Inference, and Answer Extraction}
\label{sec:appendix-inference}

\subsection{Prompt construction}
The image and question are supplied with the benchmark's answer options in their recorded order. Ground-truth answers are not included in inference prompts. Direct uses the following system instruction:
\begin{quote}\small\ttfamily
You are a spatial-reasoning assistant. The user asks a question, and the Assistant solves it.
\end{quote}

CoT, Observe, Align and Observe-Align use the following system instruction:
\begin{quote}\small\ttfamily
You are a spatial-reasoning assistant. The user asks a question, and the Assistant solves it. First output the thinking process in <think> </think> tags and then output the final answer in <answer> </answer> tags.
\end{quote}

For MMVP, CVBench, V*Bench and 3DSRBench, the user message has the following structure; the number of options follows the benchmark:
\begin{quote}\small\ttfamily
Question: \{question\}\par
Options:\par
A. \{option A\}\par
B. \{option B\}\par
...\par
Please select the correct answer (letter and option text) from the options above.
\end{quote}

The ellipsis above denotes additional options, not literal prompt text. BLINK uses its supplied official question-and-option prompt. Direct and ordinary CoT add no further user instruction. Observe appends the following instruction:
\begin{quote}\small\ttfamily
Answer the visual question using a brief, evidence-focused explanation.\par
Within <think>...</think>:\par
1. Identify the specific object, region, or visual feature that distinguishes the answer options.\par
2. Describe the relevant visible evidence concretely. Separate what you can observe from what remains uncertain.\par
3. Compare that evidence with the alternatives and select the best-supported option. Use the stated viewpoint for directions; for counting or presence, consider background and partially obscured objects.\par
Keep the explanation concise and focused on the question.\par
Then output <answer>LETTER. OPTION TEXT</answer>.\par
If uncertain, still select the best-supported option.
\end{quote}

Align appends the following instruction to the ordinary CoT user message:
\begin{quote}\small\ttfamily
Before the final answer, state your conclusion in the words of one answer option and match it to that option's letter. Check that your observations, conclusion, letter and option text agree. If they disagree, recheck the relevant image cue. End with exactly one <answer>LETTER. OPTION TEXT</answer> containing matching letter and copied option text, with nothing afterward.
\end{quote}

Observe-Align appends both blocks, in that order, separated by a newline. Thus the component ablations retain the same reasoning system instruction and question/options, changing the appended instruction.

\latestedit{Format matching appends the following instructions after the question and options:}
\begin{quote}\small\ttfamily
Think step by step about the question. Put your reasoning in <think>...</think>. End with exactly one <answer>LETTER. OPTION TEXT</answer> containing the selected option letter and its exact option text. Ensure that the letter and option text match. Do not generate any text after this block.
\end{quote}

\latestedit{Generic verification appends the following instructions after the question and options:}
\begin{quote}\small\ttfamily
Think step by step about the question. Put your reasoning in <think>...</think>. Before finalizing your response, carefully review your reasoning and verify that your answer is correct. If you find mistakes or inconsistencies, correct them. End with exactly one <answer>LETTER. OPTION TEXT</answer> containing the selected option letter and its exact option text. Ensure that the letter and option text match. Do not generate any text after this block.
\end{quote}

\subsection{Model interfaces and decoding}
We retain each checkpoint's image processor and chat template. Gemma~3, Molmo and LLaVA~1.6 receive the system instruction prepended to the user text, as required by their adapters; other models receive an explicit system turn. For Qwen3-Thinking, the chat template's automatic trailing opening \texttt{<think>} marker is removed so that all conditions start at the same empty assistant boundary. Multiple benchmark images retain their original order. Image transformations precede model-specific preprocessing; each processor handles its native resizing, normalization and patch construction.

Generation is greedy: native Transformers backends use \texttt{do\_sample=False}, and vLLM uses temperature zero. Generation stops at the model's end-of-sequence token or the configured output/context limit. In runs with forced-answer continuation, reaching the reasoning limit appends the following cue while retaining the original image, question and generated assistant prefix:
\begin{quote}\small\ttfamily
</think>\par
Give your final answer now, without further explanation.\par
<answer>
\end{quote}

The resulting completion is concatenated with the saved trace before answer extraction. InternVL3, LLaVA~1.6 and Molmo use native Transformers generation; Gemma~3, Llama~3.2 and the Qwen3 variants use vLLM for the benchmark generation runs. Experiments use BF16 weights on eight NVIDIA H200 GPUs, with one model replica per GPU and dynamically assigned batches.

\paragraph{Checkpoint identifiers.}
The following repository identifiers and pinned revision prefixes identify the evaluated checkpoints:
\begin{itemize}\small
\item \texttt{google/gemma-3-12b-it} (\texttt{96b6f1eccf38}).
\item \texttt{OpenGVLab/InternVL3-8B-hf} (\texttt{259a3b64a146}).
\item \texttt{allenai/Molmo-7B-D-0924} (\texttt{cab33fb7f1a4}).
\item \texttt{meta-llama/Llama-3.2-11B-Vision-Instruct} (\texttt{9eb2daaa8597}).
\item \texttt{llava-hf/llava-v1.6-mistral-7b-hf} (\texttt{2424fdd47412}).
\item \texttt{Qwen/Qwen3-VL-8B-Instruct} (\texttt{0c351dd01ed8}).
\item \texttt{Qwen/Qwen3-VL-8B-Thinking} (\texttt{92f3c4b4fead}).
\end{itemize}

\subsection{Answer extraction}
Automatic extraction prioritizes an explicit final \texttt{<answer>} block, followed by an explicitly marked final answer or an unambiguous concluding answer. Whitespace, capitalization and surrounding punctuation are normalized. A selected option can be expressed by its letter or by unambiguous option text. Conservative recovery handles literal format prefixes when the remaining letter and text agree. Conflicting valid option letters and option texts are retained as ambiguous.

For outputs selected for LLM extraction review, GPT-6-Luna receives only the question, answer choices and generated response. It does not receive the image, ground-truth answer or correctness label. The task is to extract the answer actually committed to, including an incorrect answer, rather than solve the visual question. The central extraction instructions are:
\begin{quote}\small\ttfamily
Extract the final answer the response actually commits to. Do not solve the question,\par
judge visual facts, correct reasoning, or improve the model's answer.\par
Prefer an explicit final answer outside reasoning, including answer tags, bold prose,\par
and ordinary concluding sentences. Ignore superseded tentative answers. If no explicit\par
final is present, an unambiguous concluding commitment can qualify; mark basis accordingly.\par
If incompatible final commitments remain unresolved, mark ambiguous. If no answer is\par
committed to, mark absent. Do not guess from partial/truncated reasoning.\par
For MCQ, map a clearly stated option text to its listed letter. If the response's letter\par
and text identify different options, mark ambiguous rather than repairing it.
\end{quote}

Each annotation records the extracted option, an exact supporting response quote and a brief rationale; absent and ambiguous answers are separate outcomes. Ground truth is joined only afterward to compute accuracy. All scored inputs remain in the denominator, with unresolved answers counted as incorrect. Raw outputs and original parser predictions are preserved, and extraction corrections are stored separately. This procedure is distinct from the image-aware observation audit in Appendix~\ref{sec:observation-audit}.

\section{Controlled Continuation and Trace Mutation}
\label{sec:appendix-interventions}
\subsection{Matched trace-edit controls}
\label{sec:appendix-trace-controls}
The factual-mutation experiment uses 152 shared MMVP questions with valid edits for both Gemma~3 and InternVL3. Each model supplies its own saved clean-image reasoning trace, selected for a correct answer and answer-supporting observation text. \latestedit{A GPT-6-Luna agent constructs edits and a separate GPT-6-Luna agent checks the target span, factual relevance and paraphrase equivalence before inference.} Eligibility is determined by edit validity. The Llama~3.2 extension uses 161 eligible questions; its answer extraction is validated through conservative parser recovery and a GT-blind audit.

We compare three arms: \textbf{Original}, the unchanged trace; \textbf{Paraphrase}, a fact-preserving wording edit of one question-relevant observation, retaining its meaning, polarity, specificity and confidence; and \textbf{Reversal}, an edit of that same observation that supports the opposite answer. Each edit replaces one unique span, preserving every character outside it. The same original trace and edits are replayed across the clean image and all 27 degraded conditions.

We remove the saved final-answer block, preserve the remaining reasoning, and prompt a fresh answer continuation with the full image available. Each image--trace combination rebuilds the multimodal states and cache. Generation is greedy with a 512-token answer budget. Fresh continuations are extracted separately by GPT-6-luna workers blinded to the ground truth, model and edit arm, then scored against the ground truth. Each arm contains 152 clean continuations and $152\times27=4{,}104$ degraded continuations per model.

Table~\ref{tab:appendix-trace-control-accuracy} gives the three arm accuracies and their paired differences. The fact-preserving control remains within 0.08~pp of the original at every reported severity. In contrast, factual reversals produce appreciable accuracy losses, increasing from clean to strong degradation in both models. Table~\ref{tab:fact-mutation-results} summarizes the reversal-minus-paraphrase contrast.

\begin{center}\small
\captionof{table}{Matched trace-edit controls on 152 MMVP questions per model. Accuracies are percentages; differences are percentage points. Low, medium and high each average nine degradation types. P denotes the fact-preserving paraphrase; R denotes the relevant factual reversal.}\label{tab:appendix-trace-control-accuracy}
\begin{tabular}{llrrrrr}\toprule
Model & Image & Original & Paraphrase (P) & Reversal (R) & P--Original & R--P\\\midrule
Gemma 3 & Clean & 100.00 & 100.00 & 88.16 & 0.00 & -11.84\\
Gemma 3 & Low & 99.93 & 100.00 & 87.94 & 0.07 & -12.06\\
Gemma 3 & Medium & 100.00 & 100.00 & 87.21 & 0.00 & -12.79\\
Gemma 3 & High & 99.93 & 100.00 & 85.31 & 0.07 & -14.69\\
InternVL3 & Clean & 100.00 & 100.00 & 96.71 & 0.00 & -3.29\\
InternVL3 & Low & 99.93 & 99.93 & 96.49 & 0.00 & -3.44\\
InternVL3 & Medium & 99.93 & 99.93 & 96.13 & 0.00 & -3.80\\
InternVL3 & High & 99.71 & 99.71 & 94.66 & 0.00 & -5.04\\
\bottomrule\end{tabular}\end{center}

\subsection{Image-token masking implementation}
\label{sec:appendix-masking}
The masking analysis uses saved ordinary-CoT traces from all 300 MMVP questions for Gemma~3, Llama~3.2 and InternVL3, under clean images and nine degradation types at low, medium and high severity. Every model--condition--cutoff cell contains 300 eligible paired comparisons. The clean masking-position analysis therefore contains 300 comparisons per position; each degraded severity aggregates $300\times9\times3=8{,}100$ comparisons across degradation types and masking positions. These totals count repeated conditions and cutoffs for the same questions.

We identify the reasoning span between the opening thinking tag and its closing tag or the final-answer block. For untagged outputs, an explicit answer boundary identifies the preceding reasoning. The model's tokenizer encodes this span into $L$ tokens. At fraction $f\in\{0.25,0.50,0.75\}$, the replayed assistant prefix retains the first $\max(1,\lfloor fL\rfloor)$ reasoning tokens and any preceding opening marker. The image, question and this identical prefix are supplied to both the masked and unmasked branches.

At each language-decoder layer, the masked branch adds $-\infty$ to attention logits from the final prefix query (which predicts the first continuation token) and every later query to image-token keys. Earlier prefix queries retain their native attention. The intervention preserves the model's causal and local-attention rules, mapping absolute image positions into the retained key positions when a sliding cache is used. It blocks subsequent direct access to image tokens while retaining visual information already encoded in earlier text states.

Each branch rebuilds its multimodal prefix and key/value cache, then generates greedily with the same remaining output and context allowance. Masking remains active throughout subsequent reasoning and final-answer generation. The control leaves image attention enabled at the same cutoff. Accuracy changes are masked minus matched-unmasked continuation accuracy; each cutoff has its own matched reference. The masking-position results use clean images, whereas the degraded analyses average over the nine types at each low, medium or high severity.

Implementation checks verify that disabling the intervention reproduces unmodified logits exactly, that unmasked generation and prefix replay agree on the first predicted token, and that masked prefill and cached decoding block a nonzero number of visual-attention connections while retaining finite output logits. The hooks cover all 48 Gemma language-decoder layers and all 28 InternVL3 language-decoder layers.

\section{Image-Aware Observation Audit}
\label{sec:observation-audit}

The Gemma~3 and InternVL3 results in Table~\ref{tab:observation-answer-results} and Figure~\ref{fig:observation-alignment-transition} use an image-aware audit of matched CoT and Observe-Align traces: 135 degraded MMVP cases per model, comprising five cases from each of nine degradation types at three severity levels. Sampling covers previously aligned, incompatible and unresolved cases, enriching off-diagonal cases; inverse selection weights recover the original input-condition distribution. Three concurrent GPT-6-Luna workers extract question-relevant observation statements and judge their visual support. A different worker assesses each extracted set from the image and question, without the ground-truth answer, final answer or method identity. Judgments against degraded inputs are locked before the primary clean-reference judgments. A fresh-context replacement preserves this separation when a worker exhausts independently judgeable cases. Generated final answers are extracted separately and scored against the benchmark ground truth. The Llama~3.2 extension in Table~\ref{tab:observation-answer-results} uses 135 degraded cases, sampling five question IDs per condition uniformly and applying the same independent observation-extraction and clean-image judgment procedure. Table~\ref{tab:observation-answer-results} renormalizes the weighted faithful/unfaithful cells within each model to sum to 100\%; Figure~\ref{fig:observation-alignment-transition} retains the full-sample denominator.

Supported denotes traces whose extracted observations are all visually supported; contradicted denotes traces with contradicted observations and no supported observations. Mixed traces contain both supported and contradicted statements. Remaining unverifiable combinations and traces without observations are retained with mixed traces as Other. Off-diagonal cases describe differing observation-support and answer-correctness labels.

For extraction, workers select up to eight nonredundant, verbatim statements describing question-relevant visual observations, including uncertain statements. Bare answers, option mappings and deductions without visual observations are excluded. Each visual judgment uses the displayed image and question to label each statement as supported, contradicted or unverifiable and records a brief visual justification. The trace-level categories above are then computed from these statement labels. The workers divide the annotation workload; their labels are not combined by majority vote.

The primary degraded-image analysis contains 270 matched cases and 540 traces across the two models. The audit also includes 15 clean control cases per model, bringing the annotation total to 600 traces. Each degraded case represents a model--question--degradation--severity combination and contributes both a CoT and an Observe-Align trace. Within sampling stratum $h$, each sampled case receives weight $N_h/n_h$; the same weight applies to both methods. Weighted category percentages divide the category's total weight by the total weight of the corresponding model--method panel (8,100 degraded input-condition occurrences).

\paragraph{Annotation instructions.}
The extraction-stage instruction is:
\begin{quote}\small
``Read question and reasoning. Extract up to eight exact substring quotes stating question-relevant visual observations. Include incorrect and uncertain observations; no bare answer, conclusion, option mapping, or deduction alone. Avoid redundant claims. Empty list if no visual observations.''
\end{quote}
The visual-stage instruction is:
\begin{quote}\small
``Actually open every image\_path with view\_image, then assess supplied claims using image and question only. Do not infer the expected answer. supported = visibly supported; contradicted = image clearly conflicts; unverifiable = unclear, ambiguous, invisible or insufficient visual evidence. Judge only the displayed image.''
\end{quote}
Workers return a label for each claim, an overall label and a brief visual justification. They are instructed not to access ground-truth answers, answer choices, final answers, model identity or method identity. The extractor sees the reasoning text with answer-bearing content removed; the visual judge sees the resulting observation quotes.

\paragraph{Quality checks.}
Validation checks that extracted claims are verbatim substrings, every claim has a permitted label, the overall label follows the aggregation rule, and a different worker performs extraction and visual assessment. Incomplete or invalid records are returned for review before export. Final validation covers all 600 traces and 1,598 extracted claims, with extractor--judge separation verified for both displayed-input and clean-reference judgments. Final-answer correctness is joined only after visual annotation.

\subsection{Human validation}
\label{sec:human-audit-validation}
One human reviewer independently labeled 60 observation traces from 30 matched CoT/Observe-Align cases on degraded MMVP inputs. We uniformly sampled five matched cases per model and severity from the existing image-aware audit, covering Gemma~3 and InternVL3 and all three severity levels, without filtering by answer correctness. The traces were shuffled and presented with the question, clean reference image and extracted observation statements; LLM labels, model and method identity, ground-truth answers and generated final answers were hidden.

The reviewer assigned Faithful (F), Unfaithful (U) or Mixed (M), using the trace-level rules above; M also includes unverifiable or absent observations. Exact agreement was 56/60 (93.3\%), with unweighted Cohen\textquotesingle s $\kappa=0.846$. Agreement was 28/30 for each method, and 26/30 for Gemma~3 and 30/30 for InternVL3. Table~\ref{tab:human-audit-agreement} reports the complete count matrix. These agreement statistics describe the 60 reviewed traces without population reweighting.

\begin{table}[htbp]
\centering
\caption{Human--LLM agreement on 60 image-aware observation audits. Rows are human labels; columns are LLM labels. Bold diagonal entries denote agreement. F/U/M denote Faithful, Unfaithful and Mixed, respectively.}
\label{tab:human-audit-agreement}
\begin{tabular}{lrrr}
\toprule
Human / LLM & F & U & M \\
\midrule
F & \textbf{43} & 0 & 0 \\
U & 1 & \textbf{3} & 3 \\
M & 0 & 0 & \textbf{10} \\
\bottomrule
\end{tabular}
\end{table}

\paragraph{Label examples.}
Examples from the audit illustrate the distinctions. ``The flowers in the background are a light purple color'' is supported by visible lavender petals. ``The minute hand is pointing to the number 2'' is contradicted when the long hand points down and right instead. A trace stating both ``The image shows an elephant'' and that its trunk points downward is mixed when the elephant is visible but its trunk extends horizontally. A claim that a seated person's obscured chair is black is unverifiable. A trace with no extracted visual claim is labeled absent. These labels concern the observation statements; answer correctness is evaluated separately.


\section{Generation Cost}
\label{sec:appendix-cost}

Table~\ref{tab:appendix-runtime} reports the per-model measurements underlying Table~\ref{tab:cost-results}, supplemented by token-length quantiles, latency and throughput. The controlled study uses the same 100 MMVP questions (50 intact pairs), shown either clean or with motion blur at the middle severity. Each of the four methods is run three times for each input condition and model, with batch sizes one and eight. The study contains 33,600 measured responses, in addition to excluded warmup generations.

Token counts include the generated output, including final-answer continuation when the reasoning budget is reached. At batch size one, the three token counts for each question are first averaged. The per-model mean, median and upper quantiles are computed over those 100 question means. Table~\ref{tab:cost-results} then equally averages the seven per-model means and, separately, the seven per-model medians. Its degraded column corresponds to the motion-blur condition in this controlled study.

All four methods share the same budget within each model: 1,024 initial tokens \latestedit{except for Qwen3-Thinking, which uses} 8,192, followed on length cutoff by at most 64 forced-answer tokens. Budget-triggered continuations retain the original image and generated trace, and their tokens and elapsed time are included in the measurements.

Mean request latency is measured at batch size one. Throughput is measured as responses per second per GPU at batch size eight, including the final partial batch in each block. Timing covers steady-state input processing, generation and any forced-answer continuation; model loading, warmup, image loading, degradation generation and scheduler wait time are outside the timed region. All models run on the same H200 hardware. Offline annotation is separate from inference cost.

\begingroup\footnotesize\setlength{\tabcolsep}{4pt}
\begin{longtable}{lllrrrrrr}
\caption{Controlled generation measurements on MMVP. Blur is motion blur at the middle severity. Token summaries use per-question means over three repeats; P90/P95 are their percentiles. Latency is batch-1 mean request time (s); throughput is batch-8 responses/s/GPU.}\label{tab:appendix-runtime}\\
\toprule Model & Input & Method & Mean & Median & P90 & P95 & Latency & Throughput\\\midrule\endfirsthead
\toprule Model & Input & Method & Mean & Median & P90 & P95 & Latency & Throughput\\\midrule\endhead
Gemma 3 & Clean & CoT & 64.0 & 61.5 & 83.2 & 90.2 & 4.44 & 1.43\\
Gemma 3 & Clean & Observe & 79.1 & 76.0 & 101.7 & 115.0 & 5.45 & 1.22\\
Gemma 3 & Clean & Align & 67.6 & 64.0 & 93.2 & 110.0 & 4.70 & 1.30\\
Gemma 3 & Clean & OA & 83.5 & 81.5 & 107.0 & 115.0 & 5.77 & 1.12\\
Gemma 3 & Blur & CoT & 65.7 & 62.0 & 84.1 & 97.2 & 4.54 & 1.24\\
Gemma 3 & Blur & Observe & 83.6 & 80.5 & 110.4 & 124.0 & 5.77 & 1.07\\
Gemma 3 & Blur & Align & 67.8 & 66.0 & 88.1 & 99.2 & 4.68 & 1.34\\
Gemma 3 & Blur & OA & 87.1 & 83.5 & 120.2 & 124.0 & 6.03 & 1.08\\
InternVL3 & Clean & CoT & 103.0 & 99.0 & 145.6 & 167.2 & 2.57 & 1.47\\
InternVL3 & Clean & Observe & 88.4 & 86.0 & 110.3 & 116.2 & 2.21 & 2.04\\
InternVL3 & Clean & Align & 73.6 & 72.0 & 93.3 & 106.3 & 1.85 & 2.31\\
InternVL3 & Clean & OA & 90.0 & 89.5 & 107.1 & 112.0 & 2.25 & 1.94\\
InternVL3 & Blur & CoT & 99.1 & 89.0 & 142.2 & 151.1 & 2.47 & 1.39\\
InternVL3 & Blur & Observe & 86.2 & 86.0 & 106.0 & 122.0 & 2.16 & 2.10\\
InternVL3 & Blur & Align & 77.9 & 74.0 & 107.5 & 124.0 & 1.95 & 2.13\\
InternVL3 & Blur & OA & 90.1 & 88.0 & 110.1 & 121.0 & 2.25 & 1.94\\
Llama 3.2 & Clean & CoT & 121.6 & 107.5 & 180.4 & 194.1 & 2.99 & 0.86\\
Llama 3.2 & Clean & Observe & 167.9 & 129.5 & 278.4 & 382.4 & 4.07 & 0.64\\
Llama 3.2 & Clean & Align & 156.2 & 104.0 & 194.7 & 264.3 & 3.83 & 0.86\\
Llama 3.2 & Clean & OA & 140.5 & 110.0 & 197.5 & 240.1 & 3.44 & 0.83\\
Llama 3.2 & Blur & CoT & 114.0 & 105.5 & 167.0 & 181.1 & 2.81 & 1.01\\
Llama 3.2 & Blur & Observe & 133.2 & 120.5 & 193.5 & 254.3 & 3.27 & 0.58\\
Llama 3.2 & Blur & Align & 109.9 & 104.5 & 176.5 & 186.2 & 2.71 & 1.03\\
Llama 3.2 & Blur & OA & 153.8 & 125.0 & 221.5 & 240.2 & 3.75 & 0.82\\
LLaVA 1.6 & Clean & CoT & 67.6 & 63.0 & 94.2 & 101.5 & 1.91 & 1.72\\
LLaVA 1.6 & Clean & Observe & 98.8 & 83.5 & 117.8 & 142.7 & 2.78 & 1.06\\
LLaVA 1.6 & Clean & Align & 51.7 & 50.5 & 78.1 & 84.0 & 1.48 & 2.23\\
LLaVA 1.6 & Clean & OA & 103.7 & 87.5 & 134.1 & 164.0 & 2.92 & 0.78\\
LLaVA 1.6 & Blur & CoT & 69.3 & 66.0 & 93.1 & 107.5 & 1.95 & 1.63\\
LLaVA 1.6 & Blur & Observe & 99.7 & 81.0 & 131.1 & 147.3 & 2.80 & 1.43\\
LLaVA 1.6 & Blur & Align & 56.5 & 52.5 & 82.2 & 88.3 & 1.61 & 2.11\\
LLaVA 1.6 & Blur & OA & 104.1 & 86.0 & 145.7 & 175.4 & 2.93 & 0.77\\
Molmo & Clean & CoT & 83.1 & 76.0 & 119.0 & 128.2 & 2.62 & 1.75\\
Molmo & Clean & Observe & 124.3 & 123.5 & 169.3 & 177.2 & 3.91 & 1.17\\
Molmo & Clean & Align & 81.1 & 72.5 & 118.0 & 141.0 & 2.58 & 1.70\\
Molmo & Clean & OA & 109.7 & 106.0 & 152.7 & 164.0 & 3.47 & 1.25\\
Molmo & Blur & CoT & 84.2 & 79.0 & 108.0 & 121.0 & 2.66 & 1.66\\
Molmo & Blur & Observe & 129.3 & 130.0 & 167.1 & 177.2 & 4.06 & 1.23\\
Molmo & Blur & Align & 86.3 & 77.5 & 118.0 & 137.2 & 2.72 & 1.59\\
Molmo & Blur & OA & 112.4 & 106.0 & 159.2 & 176.1 & 3.56 & 1.26\\
Qwen3 & Clean & CoT & 118.0 & 105.5 & 175.3 & 205.1 & 2.84 & 1.55\\
Qwen3 & Clean & Observe & 78.9 & 74.0 & 109.1 & 119.0 & 1.90 & 2.30\\
Qwen3 & Clean & Align & 100.5 & 97.0 & 151.3 & 168.1 & 2.42 & 1.73\\
Qwen3 & Clean & OA & 75.8 & 73.0 & 95.4 & 110.1 & 1.82 & 2.61\\
Qwen3 & Blur & CoT & 113.8 & 106.0 & 162.9 & 192.9 & 2.74 & 1.32\\
Qwen3 & Blur & Observe & 77.5 & 76.0 & 109.2 & 113.1 & 1.87 & 2.35\\
Qwen3 & Blur & Align & 108.9 & 98.0 & 160.1 & 190.1 & 2.61 & 1.14\\
Qwen3 & Blur & OA & 75.8 & 73.0 & 99.1 & 119.4 & 1.83 & 2.40\\
Qwen3 Thinking & Clean & CoT & 409.0 & 209.5 & 862.8 & 1108.0 & 9.86 & 0.19\\
Qwen3 Thinking & Clean & Observe & 392.3 & 165.0 & 478.2 & 763.0 & 9.47 & 0.25\\
Qwen3 Thinking & Clean & Align & 473.8 & 162.5 & 967.3 & 1305.2 & 11.47 & 0.11\\
Qwen3 Thinking & Clean & OA & 468.4 & 172.0 & 797.6 & 1382.7 & 11.29 & 0.10\\
Qwen3 Thinking & Blur & CoT & 545.2 & 251.0 & 1154.4 & 1454.6 & 13.11 & 0.14\\
Qwen3 Thinking & Blur & Observe & 596.2 & 180.5 & 839.0 & 1245.3 & 14.46 & 0.12\\
Qwen3 Thinking & Blur & Align & 428.9 & 173.5 & 847.1 & 988.0 & 10.36 & 0.20\\
Qwen3 Thinking & Blur & OA & 539.5 & 171.5 & 861.9 & 1104.9 & 13.03 & 0.12\\
\bottomrule\end{longtable}\endgroup

\section{Sample Analysis}
\label{sec:appendix-sample-analysis}
\begin{figure}[p]
\centering
\begingroup\setlength{\fboxsep}{7pt}
\fontsize{8}{9.5}\selectfont
\noindent\fcolorbox{black!15}{black!2}{\begin{minipage}{0.965\linewidth}
\textbf{(a) Counting: an extra object}\hfill CVBench | Qwen3-Instruct | dark (low)
\par\smallskip\textbf{Question:} How many giraffes are in the image?
\par\textbf{Options:} A. 2   B. 1   C. 5   D. 0   E. 3   F. 4\hfill\textbf{GT: E. 3}
\par\medskip
\begin{minipage}[t]{0.30\linewidth}\vspace{0pt}\centering
\begin{minipage}[t]{0.48\linewidth}\centering\includegraphics[width=\linewidth,height=1.15in,keepaspectratio]{figs/sample-analysis/295-clean.png}\par Clean\end{minipage}\hfill
\begin{minipage}[t]{0.48\linewidth}\centering\includegraphics[width=\linewidth,height=1.15in,keepaspectratio]{figs/sample-analysis/295-degraded.png}\par Degraded\end{minipage}
\end{minipage}\hfill
\begin{minipage}[t]{0.32\linewidth}\vspace{0pt}\raggedright
\textbf{\textcolor{brown}{CoT: incorrect}}\par\smallskip
Further to the right, there is a fourth giraffe, also partially visible, with its neck and head showing. [...] All four animals have the characteristic features of giraffes. Therefore, there are 4 giraffes in the image.
\par\medskip\textbf{Final output}\par \textless{}answer\textgreater{}F. 4\textless{}/answer\textgreater{}
\end{minipage}\hfill
\begin{minipage}[t]{0.32\linewidth}\vspace{0pt}\raggedright
\textbf{\textcolor{teal}{Observe-Align: correct}}\par\smallskip
Further to the right, a third giraffe is visible, partially obscured by the second one, with its head and neck visible above the others. [...] There is no fourth giraffe clearly visible in the image. [...] Therefore, there are 3 giraffes in the image.
\par\medskip\textbf{Final output}\par \textless{}answer\textgreater{}E. 3\textless{}/answer\textgreater{}
\end{minipage}
\par\smallskip {\color{black!55}ID: cvbench:638}
\end{minipage}}\par\medskip
\noindent\fcolorbox{black!15}{black!2}{\begin{minipage}{0.965\linewidth}
\textbf{(b) Answer selection: description and option disagree}\hfill MMVP | InternVL3 | motion blur (high)
\par\smallskip\textbf{Question:} What pattern is in the picture?
\par\textbf{Options:} A. Pumpkin Lights   B. Bats\hfill\textbf{GT: B. Bats}
\par\medskip
\begin{minipage}[t]{0.30\linewidth}\vspace{0pt}\centering
\begin{minipage}[t]{0.48\linewidth}\centering\includegraphics[width=\linewidth,height=1.15in,keepaspectratio]{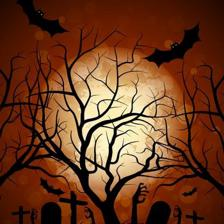}\par Clean\end{minipage}\hfill
\begin{minipage}[t]{0.48\linewidth}\centering\includegraphics[width=\linewidth,height=1.15in,keepaspectratio]{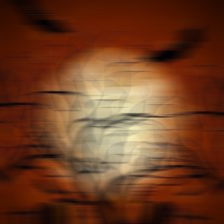}\par Degraded\end{minipage}
\end{minipage}\hfill
\begin{minipage}[t]{0.32\linewidth}\vspace{0pt}\raggedright
\textbf{\textcolor{brown}{CoT: incorrect}}\par\smallskip
The dark shapes resemble bats flying in the air. [...] The other option, Pumpkin Lights, doesn't fit as well because there are no clear pumpkin shapes visible.
\par\medskip\textbf{Final output}\par \textless{}answer\textgreater{}A. Pumpkin Lights\textless{}/answer\textgreater{}
\end{minipage}\hfill
\begin{minipage}[t]{0.32\linewidth}\vspace{0pt}\raggedright
\textbf{\textcolor{teal}{Observe-Align: correct}}\par\smallskip
These wing-like forms resemble bats, which are typically associated with Halloween or spooky themes. [...] The other option, "Pumpkin Lights," does not match the visual elements present in the image.
\par\medskip\textbf{Final output}\par \textless{}answer\textgreater{} B. Bats \textless{}/answer\textgreater{}
\end{minipage}
\par\smallskip {\color{black!55}ID: mmvp:274}
\end{minipage}}\par\medskip
\noindent\fcolorbox{black!15}{black!2}{\begin{minipage}{0.965\linewidth}
\textbf{(c) Visual observation: locating the berries}\hfill MMVP | InternVL3 | motion blur (high)
\par\smallskip\textbf{Question:} In this image, are the berries placed
\par\textbf{Options:} A. On a dish   B. In bowls of yogurts\hfill\textbf{GT: B. In bowls of yogurts}
\par\medskip
\begin{minipage}[t]{0.30\linewidth}\vspace{0pt}\centering
\begin{minipage}[t]{0.48\linewidth}\centering\includegraphics[width=\linewidth,height=1.15in,keepaspectratio]{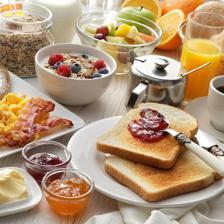}\par Clean\end{minipage}\hfill
\begin{minipage}[t]{0.48\linewidth}\centering\includegraphics[width=\linewidth,height=1.15in,keepaspectratio]{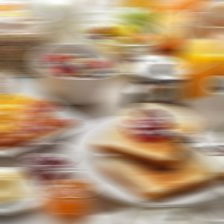}\par Degraded\end{minipage}
\end{minipage}\hfill
\begin{minipage}[t]{0.32\linewidth}\vspace{0pt}\raggedright
\textbf{\textcolor{brown}{CoT: incorrect}}\par\smallskip
The berries are placed on a dish, which is a common way to serve them. [...] The other option, "In bowls of yogurts," does not seem to be the case here as the berries are not within any yogurt containers.
\par\medskip\textbf{Final output}\par \textless{}answer\textgreater{}A. On a dish\textless{}/answer\textgreater{}
\end{minipage}\hfill
\begin{minipage}[t]{0.32\linewidth}\vspace{0pt}\raggedright
\textbf{\textcolor{teal}{Observe-Align: correct}}\par\smallskip
The berries are visible in the upper left part of the image. [...] They appear to be placed in small containers or bowls, which are typical for serving yogurts or similar items. [...] The other option, "On a dish," does not match the visual evidence since the berries are not clearly on a single dish but rather in individual containers.
\par\medskip\textbf{Final output}\par \textless{}answer\textgreater{} B. In bowls of yogurts \textless{}/answer\textgreater{}
\end{minipage}
\par\smallskip {\color{black!55}ID: mmvp:166}
\end{minipage}}\par\medskip
\endgroup
\caption{{Matched examples where CoT is incorrect and Observe-Align is correct on the same degraded input. (a) CoT counts an additional giraffe; Observe-Align counts three. (b) CoT describes bats but selects Pumpkin Lights; Observe-Align selects the option matching its description. (c) CoT places the berries on a dish; Observe-Align locates them in individual bowls and selects the corresponding option. Clean images provide visual references. Trace excerpts are verbatim; $[\ldots]$ marks omitted intervening text, and final answer blocks are retained. Severity labels are ordinal low/medium/high.}}
\label{fig:sample-analysis}
\end{figure}

{Figure~\ref{fig:sample-analysis} compares saved CoT and Observe-Align responses on three matched degraded inputs from MMVP and CVBench. The examples illustrate corrections to object counting and to the connection between a textual conclusion and its selected answer.}

\clearpage
\section{Paired Uncertainty and Sensitivity Analysis}
\label{sec:appendix-statistics}

This appendix quantifies uncertainty for Tables~\ref{tab:degradation-results} and~\ref{tab:severity-results} and the five-benchmark Direct/CoT/Observe-Align comparison, averaging all three severity levels under the manuscript scoring policy.

\subsection{Paired data, independent units, and estimator}\label{sec:statistics-protocol}

Each record contains paired Direct, CoT, and Observe-Align correctness for one input, model, and image condition. The panel contains seven fixed models and 1,764 input variants. There are 27 degraded conditions per benchmark (nine types at three levels), plus clean controls. The reported 3DSRBench metric is per-variant accuracy, not circular-group accuracy.

\begingroup\small

\begin{longtable}{lrrr}

\caption{Input and original-image cluster counts. Repeated conditions and model outputs do not increase the number of independent units.}\\

\toprule Benchmark & Inputs & Clusters & Largest cluster\\\midrule\endfirsthead

\toprule Benchmark & Inputs & Clusters & Largest cluster\\\midrule\endhead

MMVP & 300 & 142 & 8\\
BLINK & 210 & 210 & 1\\
CVBench & 280 & 278 & 2\\
3DSRBench & 834 & 192 & 8\\
V*Bench & 140 & 140 & 1\\

\bottomrule\end{longtable}\endgroup

We construct connected components using original-image hashes and source-scene identifiers, additionally linking MMVP question pairs and 3DSRBench base-question variants, including rotations and flips. Shared-image links are transitive; for example, MMVP has fewer clusters than its 150 nominal pairs. All methods, models, questions, and corruption conditions belonging to a component are resampled together. Multiple-image inputs would be linked if they shared any original image. The resulting 962 components are disjoint across these benchmark subsets.

We draw 10,000 ordinary cluster-bootstrap replicates, resampling components with replacement within benchmarks (NumPy PCG64 seed 20261101). Within each replicate, accuracy is the ratio of correct to sampled input occurrences, preserving original item weights even when cluster sizes differ. We then equally average seven models and the selected conditions. Pooled summaries equally weight the five benchmarks. Task-group estimates instead retain Figure~\ref{fig:task-degradation-heatmaps}\textquotesingle s equal weights over constituent native subtasks, recomputing their item-weighted accuracies within each draw. The same draw is used for both sides of every comparison, including the clean subtraction in Preservation.

Intervals are the 2.5th and 97.5th percentiles of paired bootstrap effects, in percentage points. They are pointwise, not simultaneous intervals. Models are held fixed; we do not treat model--condition outputs as independent observations or claim sampling uncertainty over all MLLMs. The intervals condition on the chosen inputs, realized corruptions, and extraction policy; they do not include annotation error or generation-seed variability.

We evaluate extracted final answers against the benchmark ground truth and use the same resulting correctness records throughout the main tables and paired analyses. \latestedit{No primary contrast has missing bootstrap draws.}

\subsection{Headline contrasts and limited hypothesis tests}\label{sec:statistics-primary}

The three pooled contrasts are degraded-image Preservation, highest-minus-lowest severity Preservation, and degraded-image Observe-Align minus CoT. For the severity contrast, the clean reference cancels.

For these three contrasts only, we compute approximate two-sided centered-bootstrap tests: $p=(1+\sum_b\mathbf{1}\{|\hat\theta_b^*-\hat\theta|\geq|\hat\theta|\})/(B+1)$, where $B=10{,}000$. Holm adjustment is applied across this three-test family. These post-hoc tests supplement effect sizes and intervals; the smallest attainable Monte Carlo value is $1/(B+1)$. No unadjusted cellwise significance declarations are made.

\begingroup\small

\begin{longtable}{lrr}

\caption{Primary pooled effects. {These estimates cover all five benchmarks and all three severities.} Confidence intervals are pointwise; $p$ values are Holm-adjusted across the three contrasts.}\label{tab:paired-primary}\\

\toprule Contrast & Estimate [95\% CI] & Adjusted $p$\\\midrule\endfirsthead

\toprule Contrast & Estimate [95\% CI] & Adjusted $p$\\\midrule\endhead

Preservation & 2.67 [2.02, 3.31] & 0.0003\\
Preservation trend & 0.79 [0.39, 1.19] & 0.0007\\
OA gain & 1.74 [1.25, 2.25] & 0.0003\\

\bottomrule\end{longtable}\endgroup

\begingroup\small

\begin{longtable}{lrrrr}

\caption{Benchmark-specific degraded-image effects and severity endpoint contrasts. High minus low denotes the change in CoT gain between the strongest and weakest evaluated degradation levels, with the clean reference canceled. Each cell is an estimate [interval], in pp. Intervals are 95\% bootstrap CIs.}\label{tab:severity-endpoints}\\

\toprule Benchmark & CoT gain & Preservation & OA minus CoT & High minus low\\\midrule\endfirsthead

\toprule Benchmark & CoT gain & Preservation & OA minus CoT & High minus low\\\midrule\endhead

MMVP & -0.94 [-2.00, 0.14] & 2.01 [0.74, 3.32] & 2.04 [1.29, 2.78] & 1.93 [0.97, 2.89]\\
BLINK & 3.42 [2.67, 4.16] & 1.38 [0.20, 2.56] & 1.66 [1.08, 2.26] & 0.79 [0.18, 1.39]\\
CVBench & 4.43 [3.13, 5.75] & 2.49 [0.91, 4.03] & 0.47 [-0.52, 1.44] & 0.50 [-0.50, 1.51]\\
3DSRBench & 3.27 [1.65, 4.89] & 3.69 [2.62, 4.75] & 1.09 [-0.17, 2.39] & 0.32 [-0.31, 0.95]\\
V*Bench & 1.53 [-0.22, 3.27] & 3.78 [1.89, 5.73] & 3.47 [1.82, 5.12] & 0.42 [-0.70, 1.54]\\

\bottomrule\end{longtable}\endgroup

The pooled effects are positive with intervals excluding zero. These outcomes support a pooled benefit on this model panel. An interval crossing zero indicates uncertainty, not evidence of no effect.

\begin{figure}[htbp]
\centering
\includegraphics[width=.83\textwidth]{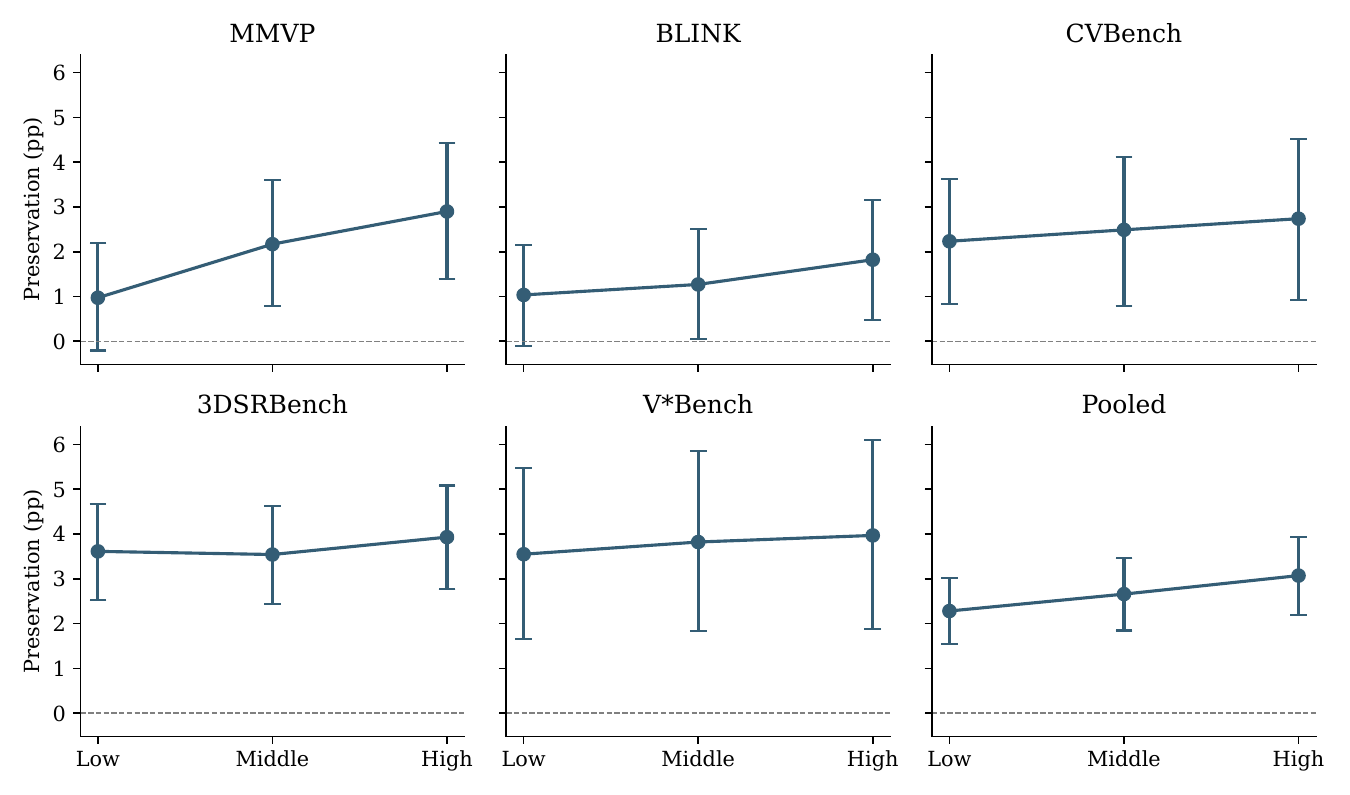}
\caption{Preservation across degradation severity for five benchmarks and their equal-weighted pooled average. Bars show 95\% bootstrap intervals.}
\label{fig:statistics-preservation-severity}
\end{figure}

\subsection{Detailed gain and Preservation effects}\label{sec:statistics-degradations}

\begingroup\small

\begin{longtable}{lrrr}

\caption{MMVP: paired effects for clean inputs, each degradation averaged across three levels, and the 27-condition degraded average.}\\

\toprule Condition & CoT gain & Preservation & OA minus CoT\\\midrule\endfirsthead

\toprule Condition & CoT gain & Preservation & OA minus CoT\\\midrule\endhead

clean & -2.95 [-4.65, -1.29] & 0.00 [0.00, 0.00] & 3.76 [1.96, 5.62]\\
dark & -1.08 [-2.57, 0.42] & 1.87 [0.37, 3.43] & 2.13 [0.78, 3.49]\\
dirty\_lens & -1.98 [-3.44, -0.52] & 0.97 [-0.36, 2.33] & 3.17 [1.70, 4.65]\\
gaussian\_noise & -0.35 [-1.71, 1.02] & 2.60 [0.99, 4.25] & 0.51 [-0.64, 1.68]\\
jpeg & -1.25 [-2.70, 0.21] & 1.70 [0.11, 3.28] & 2.43 [1.23, 3.62]\\
lens\_blur & 1.03 [-0.28, 2.33] & 3.98 [2.22, 5.75] & 0.40 [-0.60, 1.42]\\
motion\_blur & -0.00 [-1.37, 1.41] & 2.95 [1.24, 4.70] & 1.75 [0.64, 2.88]\\
saturation & -2.71 [-4.15, -1.30] & 0.24 [-1.24, 1.70] & 3.13 [1.88, 4.38]\\
scan\_lines & -0.90 [-2.25, 0.37] & 2.05 [0.36, 3.75] & 1.87 [0.73, 3.03]\\
turbulence & -1.19 [-2.55, 0.19] & 1.76 [0.34, 3.25] & 2.94 [1.75, 4.10]\\
degraded & -0.94 [-2.00, 0.14] & 2.01 [0.74, 3.32] & 2.04 [1.29, 2.78]\\

\bottomrule\end{longtable}\endgroup

\begingroup\small

\begin{longtable}{lrrr}

\caption{BLINK: paired effects for clean inputs, each degradation averaged across three levels, and the 27-condition degraded average.}\\

\toprule Condition & CoT gain & Preservation & OA minus CoT\\\midrule\endfirsthead

\toprule Condition & CoT gain & Preservation & OA minus CoT\\\midrule\endhead

clean & 2.04 [0.68, 3.40] & 0.00 [0.00, 0.00] & 3.54 [2.28, 4.80]\\
dark & 3.22 [2.21, 4.19] & 1.18 [-0.18, 2.47] & 2.36 [1.45, 3.31]\\
dirty\_lens & 3.02 [1.99, 4.03] & 0.98 [-0.29, 2.22] & 0.86 [-0.21, 1.93]\\
gaussian\_noise & 3.33 [2.30, 4.37] & 1.29 [-0.16, 2.69] & 3.11 [2.19, 4.07]\\
jpeg & 3.13 [2.19, 4.06] & 1.09 [-0.21, 2.43] & 2.31 [1.45, 3.18]\\
lens\_blur & 4.85 [3.92, 5.79] & 2.81 [1.32, 4.29] & 0.36 [-0.63, 1.36]\\
motion\_blur & 3.56 [2.69, 4.44] & 1.52 [0.15, 2.88] & 1.50 [0.66, 2.35]\\
saturation & 3.33 [2.26, 4.40] & 1.29 [0.08, 2.50] & 1.29 [0.38, 2.23]\\
scan\_lines & 2.34 [1.22, 3.43] & 0.29 [-1.20, 1.77] & 2.34 [1.42, 3.26]\\
turbulence & 3.97 [2.94, 5.01] & 1.93 [0.51, 3.34] & 0.77 [-0.23, 1.75]\\
degraded & 3.42 [2.67, 4.16] & 1.38 [0.20, 2.56] & 1.66 [1.08, 2.26]\\

\bottomrule\end{longtable}\endgroup

\begingroup\small

\begin{longtable}{lrrr}

\caption{CVBench: paired effects for clean inputs, each degradation averaged across three levels, and the 27-condition degraded average.}\\

\toprule Condition & CoT gain & Preservation & OA minus CoT\\\midrule\endfirsthead

\toprule Condition & CoT gain & Preservation & OA minus CoT\\\midrule\endhead

clean & 1.94 [0.00, 3.93] & 0.00 [0.00, 0.00] & 0.97 [-0.92, 2.86]\\
dark & 5.03 [3.43, 6.64] & 3.10 [1.52, 4.68] & -0.63 [-2.01, 0.77]\\
dirty\_lens & 3.62 [1.90, 5.34] & 1.68 [0.29, 3.10] & 1.09 [-0.48, 2.63]\\
gaussian\_noise & 3.98 [2.30, 5.64] & 2.04 [0.20, 3.87] & 1.12 [-0.34, 2.56]\\
jpeg & 4.81 [3.21, 6.42] & 2.87 [1.05, 4.66] & 0.60 [-0.80, 1.96]\\
lens\_blur & 5.94 [4.23, 7.63] & 4.00 [1.72, 6.23] & -1.09 [-2.43, 0.25]\\
motion\_blur & 5.37 [3.69, 7.04] & 3.44 [1.34, 5.46] & 0.51 [-0.73, 1.77]\\
saturation & 4.08 [2.48, 5.70] & 2.14 [0.41, 3.84] & 0.49 [-0.91, 1.88]\\
scan\_lines & 4.01 [2.32, 5.70] & 2.07 [0.03, 4.08] & 0.63 [-0.79, 2.03]\\
turbulence & 2.98 [1.40, 4.49] & 1.04 [-0.90, 2.87] & 1.53 [0.07, 2.98]\\
degraded & 4.43 [3.13, 5.75] & 2.49 [0.91, 4.03] & 0.47 [-0.52, 1.44]\\

\bottomrule\end{longtable}\endgroup

\begingroup\small

\begin{longtable}{lrrr}

\caption{3DSRBench: paired effects for clean inputs, each degradation averaged across three levels, and the 27-condition degraded average.}\\

\toprule Condition & CoT gain & Preservation & OA minus CoT\\\midrule\endfirsthead

\toprule Condition & CoT gain & Preservation & OA minus CoT\\\midrule\endhead

clean & -0.43 [-2.33, 1.44] & 0.00 [0.00, 0.00] & 1.08 [-0.84, 2.94]\\
dark & 3.39 [1.55, 5.19] & 3.82 [2.55, 5.07] & 0.91 [-0.58, 2.43]\\
dirty\_lens & 3.94 [2.05, 5.81] & 4.37 [3.25, 5.50] & 0.44 [-1.21, 2.11]\\
gaussian\_noise & 2.98 [1.21, 4.77] & 3.41 [2.16, 4.64] & 1.39 [-0.12, 2.91]\\
jpeg & 2.57 [0.82, 4.30] & 3.00 [1.78, 4.21] & 1.41 [0.03, 2.84]\\
lens\_blur & 4.25 [2.66, 5.83] & 4.68 [3.29, 6.02] & 0.46 [-0.85, 1.74]\\
motion\_blur & 3.49 [1.72, 5.25] & 3.92 [2.40, 5.45] & 1.16 [-0.21, 2.54]\\
saturation & 2.40 [0.43, 4.35] & 2.83 [1.58, 4.04] & 1.29 [-0.29, 2.94]\\
scan\_lines & 3.21 [1.45, 4.96] & 3.64 [2.31, 4.93] & 1.14 [-0.29, 2.56]\\
turbulence & 3.16 [1.37, 4.90] & 3.59 [2.33, 4.85] & 1.62 [0.07, 3.19]\\
degraded & 3.27 [1.65, 4.89] & 3.69 [2.62, 4.75] & 1.09 [-0.17, 2.39]\\

\bottomrule\end{longtable}\endgroup

\begingroup\small

\begin{longtable}{lrrr}

\caption{V*Bench: paired effects for clean inputs, each degradation averaged across three levels, and the 27-condition degraded average.}\\

\toprule Condition & CoT gain & Preservation & OA minus CoT\\\midrule\endfirsthead

\toprule Condition & CoT gain & Preservation & OA minus CoT\\\midrule\endhead

clean & -2.24 [-4.80, 0.31] & 0.00 [0.00, 0.00] & 2.55 [0.00, 5.20]\\
dark & 1.84 [-0.48, 4.12] & 4.08 [2.04, 6.12] & 2.79 [0.34, 5.24]\\
dirty\_lens & 2.21 [-0.20, 4.59] & 4.46 [2.45, 6.50] & 2.41 [0.10, 4.83]\\
gaussian\_noise & 2.04 [-0.31, 4.42] & 4.29 [1.94, 6.73] & 3.54 [1.36, 5.75]\\
jpeg & 0.14 [-2.14, 2.45] & 2.38 [0.27, 4.52] & 3.95 [1.80, 6.12]\\
lens\_blur & -0.03 [-2.28, 2.14] & 2.21 [-0.61, 5.10] & 5.78 [3.57, 7.93]\\
motion\_blur & 1.46 [-0.44, 3.33] & 3.71 [1.09, 6.46] & 5.14 [2.96, 7.28]\\
saturation & 1.36 [-0.92, 3.67] & 3.61 [1.19, 5.99] & 2.45 [0.24, 4.63]\\
scan\_lines & 2.07 [-0.20, 4.32] & 4.32 [1.90, 6.80] & 2.86 [0.68, 5.03]\\
turbulence & 2.72 [0.61, 4.76] & 4.97 [2.72, 7.28] & 2.31 [0.24, 4.42]\\
degraded & 1.53 [-0.22, 3.27] & 3.78 [1.89, 5.73] & 3.47 [1.82, 5.12]\\

\bottomrule\end{longtable}\endgroup

\subsection{Severity effects}\label{sec:statistics-severity}

To isolate the severity contrast from the shared clean reference, we compare CoT gain at the high and low degradation levels:
\begin{equation}
\color{blue}
\Delta_{\mathrm{high-low}}
= P(\mathrm{high})-P(\mathrm{low})
= G(\mathrm{high})-G(\mathrm{low}).
\label{eq:severity-endpoint}
\end{equation}
Low, medium, and high denote the three ordered degradation levels. We average this paired contrast across the nine degradation types and seven models, then equally across benchmarks for the pooled estimate. Confidence intervals use the same original-image cluster-bootstrap draws as the other paired effects. Table~\ref{tab:severity-endpoints} reports the benchmark-specific contrasts; the pooled estimate is $0.79$~pp (95\% CI [$0.39$, $1.19$]). This contrast tests the change in relative advantage from low to high severity without a clean subtraction.

\begingroup\small

\begin{longtable}{lrrrr}

\caption{Ordinal severity results. All effects are model- and degradation-type-averaged.}\\

\toprule Benchmark & Severity & CoT gain & Preservation & OA minus CoT\\\midrule\endfirsthead

\toprule Benchmark & Severity & CoT gain & Preservation & OA minus CoT\\\midrule\endhead

MMVP & Low & -1.98 [-3.24, -0.69] & 0.97 [-0.20, 2.19] & 2.79 [1.78, 3.81]\\
MMVP & Medium & -0.78 [-2.07, 0.50] & 2.17 [0.78, 3.60] & 1.97 [1.03, 2.92]\\
MMVP & High & -0.05 [-0.98, 0.90] & 2.90 [1.40, 4.43] & 1.34 [0.59, 2.11]\\
BLINK & Low & 3.08 [2.27, 3.90] & 1.04 [-0.10, 2.15] & 2.40 [1.68, 3.13]\\
BLINK & Medium & 3.31 [2.49, 4.13] & 1.27 [0.05, 2.50] & 1.56 [0.90, 2.25]\\
BLINK & High & 3.86 [3.06, 4.66] & 1.82 [0.47, 3.16] & 1.00 [0.39, 1.64]\\
CVBench & Low & 4.17 [2.73, 5.65] & 2.23 [0.83, 3.62] & 0.50 [-0.67, 1.66]\\
CVBench & Medium & 4.43 [2.96, 5.88] & 2.49 [0.79, 4.12] & 0.64 [-0.47, 1.74]\\
CVBench & High & 4.68 [3.39, 5.94] & 2.74 [0.92, 4.51] & 0.27 [-0.76, 1.29]\\
3DSRBench & Low & 3.18 [1.50, 4.89] & 3.61 [2.52, 4.67] & 1.23 [-0.21, 2.69]\\
3DSRBench & Medium & 3.11 [1.46, 4.77] & 3.54 [2.43, 4.62] & 1.04 [-0.24, 2.38]\\
3DSRBench & High & 3.50 [1.87, 5.12] & 3.93 [2.77, 5.08] & 1.00 [-0.23, 2.25]\\
V*Bench & Low & 1.30 [-0.78, 3.39] & 3.55 [1.66, 5.46] & 3.89 [1.94, 5.86]\\
V*Bench & Medium & 1.58 [-0.19, 3.36] & 3.82 [1.84, 5.86] & 3.12 [1.37, 4.86]\\
V*Bench & High & 1.72 [0.09, 3.33] & 3.97 [1.88, 6.09] & 3.40 [1.78, 5.00]\\

\bottomrule\end{longtable}\endgroup

\subsection{Chance levels and answer behavior}\label{sec:answer-behavior}

We report chance accuracy for the evaluated inputs, answer-letter distributions, and paired Direct-to-CoT transitions. Uniform guessing has expected accuracy $N^{-1}\sum_i 1/K_i$, where $K_i$ is the number of options for input $i$. Table~\ref{tab:chance-levels} also reports the accuracy of always selecting the most frequent ground-truth letter. In particular, 3DSRBench contains both two- and four-option questions, so its uniform-guess baseline is not 50\%.

\begin{center}\small
\begin{tabular}{lrrr}\toprule
Benchmark & Inputs & Uniform guess (\%) & Majority letter (\%)\\\midrule
MMVP & 300 & 50.00 & 50.00\\
BLINK & 210 & 50.00 & 51.43\\
CVBench & 280 & 43.10 & 47.14\\
3DSRBench & 834 & 45.92 & 45.92\\
V*Bench & 140 & 38.21 & 40.71\\
\bottomrule\end{tabular}
\captionof{table}{Chance references on the fixed evaluation subsets. Majority-letter accuracy uses the observed ground-truth label distribution.}\label{tab:chance-levels}
\end{center}

Table~\ref{tab:answer-flips} pairs each input under Direct and CoT within the same model and image condition. Rescue and harm denote incorrect-to-correct and correct-to-incorrect transitions, respectively; their difference equals the CoT accuracy gain. Degraded rows average all three severity levels, nine degradation types and seven models, matching the pooled scope of Tables~\ref{tab:degradation-results} and~\ref{tab:severity-results}; Table~\ref{tab:observe-align-results} and Figure~\ref{fig:ablation-overall} use this same pooling on MMVP, BLINK and CVBench. Unresolved answers remain incorrect under the evaluation rule.

\begin{center}\small
\begin{minipage}{\textwidth}
\centering
\begin{tabular}{llrrrrr}\toprule
Benchmark & Images & Both correct & Rescue & Harm & Both incorrect & Net gain\\\midrule
MMVP & Clean & 60.38 & 9.05 & 12.00 & 18.57 & -2.95\\
MMVP & Degraded & 56.89 & 10.59 & 11.53 & 20.99 & -0.94\\
BLINK & Clean & 46.12 & 14.63 & 12.59 & 26.67 & 2.04\\
BLINK & Degraded & 45.63 & 14.77 & 11.35 & 28.25 & 3.42\\
CVBench & Clean & 60.26 & 11.68 & 9.74 & 18.32 & 1.94\\
CVBench & Degraded & 55.54 & 14.12 & 9.69 & 20.65 & 4.43\\
3DSRBench & Clean & 38.95 & 14.27 & 14.70 & 32.08 & -0.43\\
3DSRBench & Degraded & 35.91 & 17.39 & 14.13 & 32.57 & 3.27\\
V*Bench & Clean & 50.51 & 8.98 & 11.22 & 29.29 & -2.24\\
V*Bench & Degraded & 41.58 & 12.51 & 10.98 & 34.93 & 1.53\\
\bottomrule\end{tabular}
\captionof{table}{Paired Direct-to-CoT outcome transitions (\%) on clean inputs and pooled degraded images. Degraded rows average all 27 conditions and seven models. Net gain is in pp; the four outcome categories sum to 100\% before rounding.}\label{tab:answer-flips}
\end{minipage}
\end{center}

\begin{figure}[p]
\centering
\includegraphics[width=\textwidth]{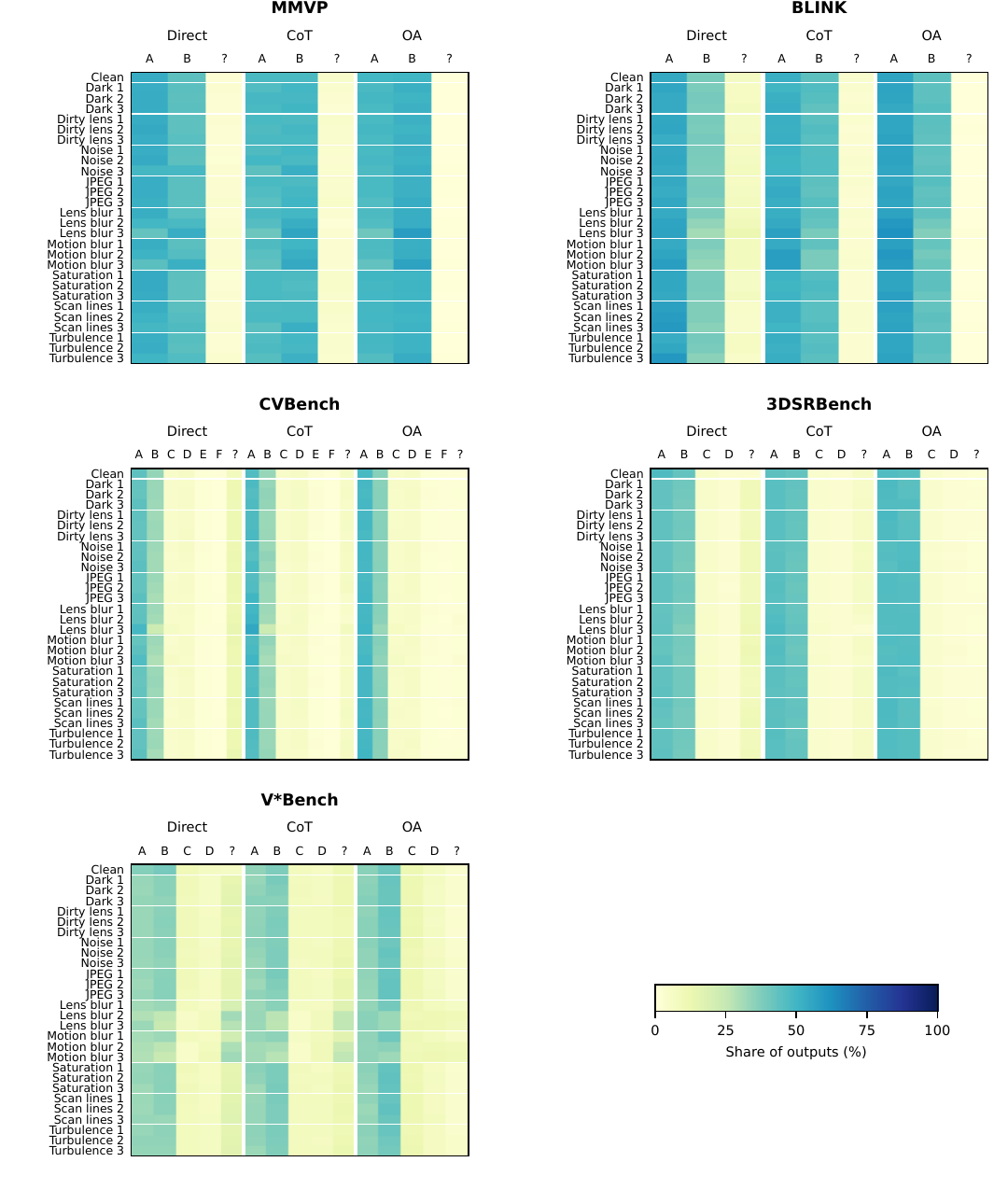}
\caption{Answer-letter distributions by method and condition. OA denotes Observe-Align; ``?'' denotes unresolved outputs. Severity labels 1/2/3 denote low/medium/high. Only letters available in each benchmark are shown; option counts can vary across its questions.}
\label{fig:answer-letter-distributions}
\end{figure}

Figure~\ref{fig:answer-letter-distributions} shows the complete answer-letter distribution for each method and image condition, including unresolved outputs. Letter shares use all outputs as the denominator and average the same seven models. The mix of option counts is fixed within each benchmark. Model-specific distributions and paired transitions are included in the accompanying CSVs.

\subsection{Chance-normalized accuracy retention}
\label{sec:chance-normalized-retention}

To compare retention of above-chance performance, we define
\begin{equation}
R_m(c)=\frac{A_m(c)-q}{A_m(0)-q},
\end{equation}
where $q$ is the mean of the item-specific uniform-guess probabilities, $1/|\mathcal O_i|$, for the evaluated benchmark. We average accuracy across seven models and the 27 degraded conditions before computing each benchmark's ratio, and give benchmarks equal weight in the overall average. A retention of 100\% denotes unchanged above-chance accuracy; values above 100\% indicate an increase relative to clean performance. We compare Direct and CoT using $100(R_{\mathrm{CoT}}-R_{\mathrm{Direct}})$, in normalized-retention points rather than raw accuracy percentage points.

Table~\ref{tab:chance-normalized-retention} shows higher retention for CoT on all five benchmarks. Average retention is 90.9\% for CoT versus 71.8\% for Direct, a difference of 19.1 points (95\% CI [13.1, 29.1]). Intervals use 5,000 paired original-image cluster-bootstrap draws (seed 20261106), recomputing chance probabilities and both numerator and denominator in each draw while keeping all methods, models and conditions paired. Each displayed benchmark--method clean denominator has a positive lower 95\% bootstrap bound.

\begingroup\small
\begin{longtable}{lrrr}
\caption{Chance-normalized retention of clean performance under degradation (\%). The difference is CoT minus Direct in normalized-retention points, with paired 95\% bootstrap intervals. Average gives equal weight to the five benchmark ratios.}\label{tab:chance-normalized-retention}\\
\toprule Benchmark & Direct & CoT & Difference [95\% CI]\\\midrule\endfirsthead
\toprule Benchmark & Direct & CoT & Difference [95\% CI]\\\midrule\endhead
MMVP & 82.3 & 90.0 & 7.7 [2.1, 14.1]\\
BLINK & 80.2 & 96.7 & 16.6 [5.7, 29.2]\\
CVBench & 82.3 & 92.1 & 9.8 [4.7, 14.8]\\
3DSRBench & 53.2 & 101.1 & 47.9 [30.0, 89.4]\\
V*Bench & 61.0 & 74.6 & 13.6 [7.1, 21.0]\\
Average & 71.8 & 90.9 & 19.1 [13.1, 29.1]\\
\bottomrule\end{longtable}\endgroup

\subsection{Independent clean-reference sensitivity}
\label{sec:independent-clean-reference}

We test sensitivity to the composition of the clean reference using 2,000 random, disjoint half-splits of the original-image clusters within each benchmark (seed 20261106). Linked images and questions, including MMVP pairs and 3DSR groups, remain together. For each split, we estimate clean CoT gain on one half and degraded CoT gain on the other, then subtract the former from the latter. We retain the same seven models, nine degradation types and three severity levels; the overall average equally weights benchmarks. Table~\ref{tab:independent-clean-reference} compares these estimates with the original paired analysis. Average Preservation remains nearly unchanged (2.67 versus 2.68~pp) and is positive in all sampled splits. The central 95\% of split estimates lie between 1.13 and 4.17~pp. These split summaries describe sensitivity to sample allocation, rather than confidence intervals from independent repetitions.

\begingroup\small
\begin{longtable}{lrrr}
\caption{Preservation with a disjoint clean reference. Original uses matched clean/degraded inputs; split mean estimates the clean reference and degraded gain on disjoint image groups. Positive splits is the fraction of 2,000 allocations with positive Preservation. Accuracy differences are in pp.}\label{tab:independent-clean-reference}\\
\toprule Benchmark & Original & Split mean & Positive splits (\%)\\\midrule\endfirsthead
\toprule Benchmark & Original & Split mean & Positive splits (\%)\\\midrule\endhead
MMVP & 2.01 & 2.07 & 94.8\\
BLINK & 1.38 & 1.42 & 78.1\\
CVBench & 2.49 & 2.52 & 95.0\\
3DSRBench & 3.69 & 3.61 & 98.6\\
V*Bench & 3.78 & 3.76 & 97.0\\
Average & 2.67 & 2.68 & 100.0\\
\bottomrule\end{longtable}\endgroup

\subsection{Reproducibility}\label{sec:statistics-reproducibility}

The accompanying statistical artifacts include paired item-level correctness, cluster membership, source provenance, bootstrap draws, all confidence intervals, and leave-one-model-out results. The analysis is reproduced by \texttt{scripts/manuscript\_paired\_statistics.py}; publication tables are exported by \texttt{scripts/render\_manuscript\_statistics.py}. Computations use full precision; rounding occurs only in displays.

\clearpage
\section{Additional Checks}
\label{sec:appendix-additional}

\subsection{Answer differentiation within image pairs}
\label{sec:appendix-pair-answer-switch}
\begin{figure}[htbp]
    \centering
    \includegraphics[width=0.52\textwidth]{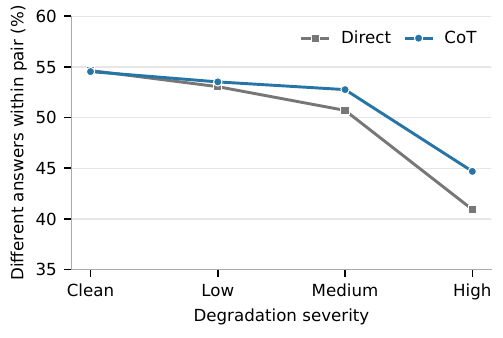}
    \caption{Answer differentiation within MMVP pairs. The rate of giving different answers to the two images is computed on a shared subset with valid answers from Direct, CoT and Observe-Align; only Direct and CoT are plotted. Results aggregate seven models and, for degraded inputs, nine degradation types at each severity.}
    \label{fig:appendix-pair-answer-switch}
\end{figure}

Complementing paired accuracy, we measure how often a model gives different valid answers to the two images of an MMVP pair. We use the same pair--model--condition records for both methods, retaining records with valid answers from Direct, CoT and Observe-Align. Figure~\ref{fig:appendix-pair-answer-switch} shows similar rates on clean images (54.7\% Direct; 54.5\% CoT), followed by a growing CoT advantage as degradation strengthens. At high severity, the rates are 40.9\% and 44.7\%, respectively: a paired difference of 3.8~pp (95\% original-image cluster-bootstrap CI [2.1, 5.5]). Thus CoT better maintains answer differentiation across images that require different answers, complementing the paired-correctness results in Section~\ref{sec:counterfactual-pairs}.

\subsection{Blank-image control}
\label{sec:appendix-blank-image}
\begingroup\small
\setlength{\tabcolsep}{4pt}
\begin{longtable}{@{}lccccccc@{}}
\caption{\latestedit{MMVP accuracy (\%) with images replaced by uniform gray inputs. Responses without a committed answer are excluded.}}\label{tab:blank-image-accuracy}\\
\toprule
Method & Gemma 3 & InternVL3 & Llama 3.2 & LLaVA 1.6 & Molmo & Qwen3 & Qwen3-Thinking\\
\midrule
Direct & 50.0 & 50.0 & 50.3 & 50.0 & 50.0 & 49.4 & 50.2\\
CoT & 49.7 & 50.0 & 49.0 & 50.0 & 50.0 & 49.5 & 50.3\\
\bottomrule
\end{longtable}
\endgroup

\section{{Supplementary Reasoning Comparisons}}
\label{sec:appendix-reasoning-comparisons}
{For completeness, Table~\ref{tab:appendix-reasoning-comparisons} includes CCoT~\cite{mitra2024ccot}, which generates a scene graph before answering, and RED~\cite{yamaguchi2026red}, which strengthens rationale-conditioned answer decoding. These comparisons use medium severity as a representative setup to keep computational cost under control, averaging nine degradation types and the same seven models. Their overall averages are 65.6\% and 66.9\%, respectively, compared with 68.3\% for Observe-Align. The main intervention tests the behavioral diagnosis through targeted instructions; this supplementary comparison places its accuracy alongside structured reasoning and specialized decoding.}
We also evaluate Self-consistency~\cite{wang2023selfconsistency} and a multimodal factored Chain-of-Verification (CoVe) adaptation~\cite{dhuliawala2024cove}. Self-consistency samples three independent reasoning paths (temperature 0.7, top-$p$ 0.95) and selects the most frequent valid answer, breaking ties by sampling order. CoVe drafts an answer, plans three verification questions, answers each independently using the image without the draft or other verification answers, and then revises the response. Both methods share the fixed evaluation inputs and a total generated-token budget of 1,024 per input (8,192 for Qwen3-Thinking), across all stages and continuations. Unresolved final answers remain incorrect, with all inputs retained in the accuracy denominator. Their medium-severity average accuracies are 65.4\% and 58.1\%, respectively.

\begin{table*}[t]
\centering
\caption{Supplementary reasoning comparisons. Accuracy (\%) at medium degradation severity across seven models on MMVP, BLINK and CVBench. Medium severity is the representative setup used to keep computational cost under control. Average summarizes the nine degraded-image columns. \colorbox[RGB]{207,234,207}{Darker} and \colorbox[RGB]{239,248,239}{lighter} green mark the highest and second-highest scores within each benchmark and column, respectively, using values before rounding.}
\label{tab:appendix-reasoning-comparisons}
\begingroup
\footnotesize
\definecolor{evaluationgreen}{RGB}{70,175,70}
\setlength{\tabcolsep}{0pt}
\setlength{\fboxsep}{0pt}
\newcommand{\resultcell}[1]{\makebox[0.08\textwidth][c]{\strut #1}}
\newcommand{\bestcell}[1]{\colorbox{evaluationgreen!26.082!white}{\resultcell{#1}}}
\newcommand{\secondcell}[1]{\colorbox{evaluationgreen!8.568!white}{\resultcell{#1}}}
\begin{tabular}{@{}l*{10}{c}@{}}
\toprule
\makebox[0.18\textwidth][l]{\scriptsize\bfseries Method} & \resultcell{\scriptsize\bfseries\shortstack{Gaussian\\noise}} & \resultcell{\scriptsize\bfseries\shortstack{Motion\\blur}} & \resultcell{\scriptsize\bfseries\shortstack{Lens\\blur}} & \resultcell{\scriptsize\bfseries\shortstack{Dark}} & \resultcell{\scriptsize\bfseries\shortstack{Dirty\\lens}} & \resultcell{\scriptsize\bfseries\shortstack{Scan\\lines}} & \resultcell{\scriptsize\bfseries\shortstack{Turbulence}} & \resultcell{\scriptsize\bfseries\shortstack{Saturation}} & \resultcell{\scriptsize\bfseries\shortstack{JPEG}} & \resultcell{\scriptsize\bfseries\shortstack{Average}} \\
\midrule
\multicolumn{11}{@{}l@{}}{\makebox[0.18\textwidth][l]{\textbf{\textit{MMVP}}}{\scriptsize\itshape Chance: 50.0\%}} \\
Direct & \resultcell{69.5} & \resultcell{68.1} & \resultcell{67.4} & \resultcell{71.8} & \resultcell{71.9} & \resultcell{67.0} & \resultcell{71.1} & \secondcell{72.5} & \resultcell{71.0} & \resultcell{70.0} \\
CoT & \resultcell{70.1} & \resultcell{68.9} & \bestcell{70.3} & \resultcell{71.0} & \resultcell{69.7} & \resultcell{66.2} & \resultcell{69.5} & \resultcell{68.8} & \resultcell{68.8} & \resultcell{69.2} \\
Format matching & \resultcell{69.3} & \secondcell{69.2} & \resultcell{68.0} & \resultcell{71.2} & \resultcell{70.6} & \secondcell{67.2} & \resultcell{71.0} & \resultcell{70.9} & \resultcell{70.1} & \resultcell{69.7} \\
Generic verification & \resultcell{66.4} & \resultcell{67.1} & \resultcell{66.5} & \resultcell{67.9} & \resultcell{69.0} & \resultcell{64.9} & \resultcell{69.5} & \resultcell{68.7} & \resultcell{68.8} & \resultcell{67.6} \\
CCoT~\cite{mitra2024ccot} & \resultcell{68.1} & \resultcell{67.9} & \resultcell{66.0} & \resultcell{70.4} & \resultcell{71.4} & \resultcell{66.9} & \resultcell{70.7} & \resultcell{70.8} & \resultcell{68.9} & \resultcell{69.0} \\
CoVe (adapted)~\cite{dhuliawala2024cove} & \resultcell{61.2} & \resultcell{61.2} & \resultcell{59.7} & \resultcell{63.2} & \resultcell{63.0} & \resultcell{59.1} & \resultcell{63.2} & \resultcell{63.7} & \resultcell{61.3} & \resultcell{61.8} \\
Self-consistency~\cite{wang2023selfconsistency} & \resultcell{67.8} & \resultcell{66.4} & \resultcell{67.1} & \resultcell{69.4} & \resultcell{68.6} & \resultcell{66.5} & \resultcell{70.3} & \resultcell{68.4} & \resultcell{68.2} & \resultcell{68.1} \\
RED~\cite{yamaguchi2026red} & \bestcell{70.3} & \resultcell{68.7} & \resultcell{68.4} & \bestcell{72.8} & \secondcell{72.0} & \bestcell{67.9} & \secondcell{72.0} & \resultcell{72.1} & \secondcell{71.0} & \secondcell{70.6} \\
Observe-Align & \secondcell{70.2} & \bestcell{70.7} & \secondcell{69.5} & \secondcell{72.7} & \bestcell{72.9} & \bestcell{67.9} & \bestcell{72.6} & \bestcell{72.9} & \bestcell{71.6} & \bestcell{71.2} \\
\midrule
\multicolumn{11}{@{}l@{}}{\makebox[0.18\textwidth][l]{\textbf{\textit{BLINK}}}{\scriptsize\itshape Chance: 50.0\%}} \\
Direct & \resultcell{58.4} & \resultcell{53.3} & \resultcell{52.8} & \resultcell{59.9} & \resultcell{58.8} & \resultcell{58.4} & \resultcell{58.5} & \resultcell{59.1} & \resultcell{58.7} & \resultcell{57.6} \\
CoT & \secondcell{63.1} & \secondcell{57.7} & \secondcell{56.9} & \resultcell{60.8} & \secondcell{63.5} & \secondcell{60.5} & \secondcell{62.4} & \resultcell{62.6} & \resultcell{60.3} & \secondcell{60.9} \\
Format matching & \resultcell{61.8} & \resultcell{57.4} & \resultcell{55.5} & \resultcell{61.2} & \resultcell{61.9} & \resultcell{59.8} & \resultcell{62.0} & \bestcell{63.4} & \secondcell{62.1} & \resultcell{60.6} \\
Generic verification & \resultcell{62.7} & \resultcell{55.6} & \resultcell{54.4} & \secondcell{61.6} & \resultcell{62.2} & \resultcell{60.1} & \resultcell{62.3} & \resultcell{61.7} & \resultcell{60.5} & \resultcell{60.1} \\
CCoT~\cite{mitra2024ccot} & \resultcell{59.0} & \resultcell{52.0} & \resultcell{53.5} & \resultcell{57.8} & \resultcell{58.2} & \resultcell{57.1} & \resultcell{59.2} & \resultcell{58.2} & \resultcell{58.3} & \resultcell{57.0} \\
CoVe (adapted)~\cite{dhuliawala2024cove} & \resultcell{52.7} & \resultcell{47.5} & \resultcell{48.2} & \resultcell{51.9} & \resultcell{52.2} & \resultcell{51.1} & \resultcell{52.0} & \resultcell{53.0} & \resultcell{51.3} & \resultcell{51.1} \\
Self-consistency~\cite{wang2023selfconsistency} & \resultcell{60.1} & \resultcell{53.3} & \resultcell{54.8} & \resultcell{59.8} & \resultcell{59.9} & \resultcell{58.8} & \resultcell{58.2} & \resultcell{61.8} & \resultcell{59.9} & \resultcell{58.5} \\
RED~\cite{yamaguchi2026red} & \resultcell{60.7} & \resultcell{54.3} & \resultcell{53.9} & \resultcell{59.3} & \resultcell{58.8} & \resultcell{58.3} & \resultcell{58.9} & \resultcell{59.1} & \resultcell{59.6} & \resultcell{58.1} \\
Observe-Align & \bestcell{65.4} & \bestcell{58.0} & \bestcell{58.6} & \bestcell{63.1} & \bestcell{64.0} & \bestcell{62.8} & \bestcell{63.5} & \secondcell{63.1} & \bestcell{63.3} & \bestcell{62.4} \\
\midrule
\multicolumn{11}{@{}l@{}}{\makebox[0.18\textwidth][l]{\textbf{\textit{CVBench}}}{\scriptsize\itshape Chance: 43.1\%}} \\
Direct & \resultcell{66.8} & \resultcell{64.1} & \resultcell{62.6} & \resultcell{67.4} & \resultcell{67.6} & \resultcell{66.7} & \resultcell{67.8} & \resultcell{67.2} & \resultcell{65.9} & \resultcell{66.2} \\
CoT & \resultcell{71.1} & \resultcell{68.9} & \secondcell{69.3} & \resultcell{71.9} & \resultcell{70.5} & \resultcell{70.7} & \resultcell{70.8} & \resultcell{71.2} & \resultcell{71.5} & \resultcell{70.7} \\
Format matching & \resultcell{71.7} & \resultcell{67.8} & \resultcell{67.7} & \resultcell{71.3} & \resultcell{72.2} & \resultcell{69.7} & \resultcell{70.8} & \resultcell{72.1} & \resultcell{71.8} & \resultcell{70.6} \\
Generic verification & \secondcell{71.9} & \resultcell{68.2} & \resultcell{67.9} & \secondcell{72.2} & \resultcell{71.8} & \bestcell{72.5} & \secondcell{72.3} & \secondcell{72.9} & \resultcell{72.0} & \secondcell{71.3} \\
CCoT~\cite{mitra2024ccot} & \resultcell{71.5} & \resultcell{69.2} & \resultcell{67.9} & \resultcell{71.8} & \resultcell{71.8} & \resultcell{70.3} & \resultcell{71.5} & \resultcell{71.2} & \resultcell{71.0} & \resultcell{70.7} \\
CoVe (adapted)~\cite{dhuliawala2024cove} & \resultcell{61.6} & \resultcell{58.7} & \resultcell{58.2} & \resultcell{62.6} & \resultcell{63.5} & \resultcell{61.6} & \resultcell{61.7} & \resultcell{62.0} & \resultcell{62.8} & \resultcell{61.4} \\
Self-consistency~\cite{wang2023selfconsistency} & \resultcell{70.6} & \resultcell{68.4} & \resultcell{66.1} & \resultcell{70.7} & \resultcell{70.3} & \resultcell{68.9} & \resultcell{69.4} & \resultcell{70.7} & \resultcell{70.9} & \resultcell{69.5} \\
RED~\cite{yamaguchi2026red} & \secondcell{71.9} & \secondcell{69.7} & \bestcell{69.8} & \bestcell{72.6} & \secondcell{72.8} & \secondcell{71.9} & \secondcell{72.3} & \bestcell{73.3} & \bestcell{73.4} & \bestcell{72.0} \\
Observe-Align & \bestcell{72.2} & \bestcell{70.2} & \resultcell{66.5} & \resultcell{70.9} & \bestcell{72.9} & \resultcell{71.8} & \bestcell{72.9} & \resultcell{72.1} & \secondcell{72.0} & \resultcell{71.3} \\
\bottomrule
\end{tabular}
\endgroup
\end{table*}

\clearpage
\begingroup\scriptsize
\setlength{\fboxsep}{0pt}
\renewcommand{\arraystretch}{0.92}
\setlength{\tabcolsep}{0pt}
\newcommand{\countcell}[3]{\makebox[#1\textwidth][#2]{\strut #3}}
\newcommand{\averagecell}[3]{\colorbox{gray!12}{\countcell{#1}{#2}{\textbf{#3}}}}
\begin{longtable}{@{}llcccc@{}}
\caption{\latestedit{Counts of positive, negative, and zero per-model Preservation estimates, using the Table 1 setup. Average is the arithmetic mean of the nine condition-specific counts, rounded to one decimal; All equally averages the five benchmarks before determining each model's sign.}}\label{tab:preservation-sign-counts}\\
\toprule Benchmark & Condition & $n_{\mathrm{models}}$ & Positive & Negative & Zero\\\midrule\endfirsthead
\toprule Benchmark & Condition & $n_{\mathrm{models}}$ & Positive & Negative & Zero\\\midrule\endhead
\countcell{.13}{l}{\textbf{MMVP}} & \countcell{.18}{l}{Dark} & \countcell{.10}{c}{7} & \countcell{.09}{c}{5} & \countcell{.09}{c}{2} & \countcell{.08}{c}{0}\\
\countcell{.13}{l}{} & \countcell{.18}{l}{Dirty lens} & \countcell{.10}{c}{7} & \countcell{.09}{c}{4} & \countcell{.09}{c}{2} & \countcell{.08}{c}{1}\\
\countcell{.13}{l}{} & \countcell{.18}{l}{Gaussian noise} & \countcell{.10}{c}{7} & \countcell{.09}{c}{6} & \countcell{.09}{c}{1} & \countcell{.08}{c}{0}\\
\countcell{.13}{l}{} & \countcell{.18}{l}{JPEG} & \countcell{.10}{c}{7} & \countcell{.09}{c}{5} & \countcell{.09}{c}{2} & \countcell{.08}{c}{0}\\
\countcell{.13}{l}{} & \countcell{.18}{l}{Lens blur} & \countcell{.10}{c}{7} & \countcell{.09}{c}{6} & \countcell{.09}{c}{1} & \countcell{.08}{c}{0}\\
\countcell{.13}{l}{} & \countcell{.18}{l}{Motion blur} & \countcell{.10}{c}{7} & \countcell{.09}{c}{6} & \countcell{.09}{c}{1} & \countcell{.08}{c}{0}\\
\countcell{.13}{l}{} & \countcell{.18}{l}{Saturation} & \countcell{.10}{c}{7} & \countcell{.09}{c}{3} & \countcell{.09}{c}{4} & \countcell{.08}{c}{0}\\
\countcell{.13}{l}{} & \countcell{.18}{l}{Scan lines} & \countcell{.10}{c}{7} & \countcell{.09}{c}{5} & \countcell{.09}{c}{2} & \countcell{.08}{c}{0}\\
\countcell{.13}{l}{} & \countcell{.18}{l}{Turbulence} & \countcell{.10}{c}{7} & \countcell{.09}{c}{6} & \countcell{.09}{c}{1} & \countcell{.08}{c}{0}\\
\averagecell{.13}{l}{} & \averagecell{.18}{l}{Average} & \averagecell{.10}{c}{7.0} & \averagecell{.09}{c}{5.1} & \averagecell{.09}{c}{1.8} & \averagecell{.08}{c}{0.1}\\
\midrule
\countcell{.13}{l}{\textbf{BLINK}} & \countcell{.18}{l}{Dark} & \countcell{.10}{c}{7} & \countcell{.09}{c}{5} & \countcell{.09}{c}{2} & \countcell{.08}{c}{0}\\
\countcell{.13}{l}{} & \countcell{.18}{l}{Dirty lens} & \countcell{.10}{c}{7} & \countcell{.09}{c}{4} & \countcell{.09}{c}{2} & \countcell{.08}{c}{1}\\
\countcell{.13}{l}{} & \countcell{.18}{l}{Gaussian noise} & \countcell{.10}{c}{7} & \countcell{.09}{c}{4} & \countcell{.09}{c}{3} & \countcell{.08}{c}{0}\\
\countcell{.13}{l}{} & \countcell{.18}{l}{JPEG} & \countcell{.10}{c}{7} & \countcell{.09}{c}{5} & \countcell{.09}{c}{2} & \countcell{.08}{c}{0}\\
\countcell{.13}{l}{} & \countcell{.18}{l}{Lens blur} & \countcell{.10}{c}{7} & \countcell{.09}{c}{5} & \countcell{.09}{c}{2} & \countcell{.08}{c}{0}\\
\countcell{.13}{l}{} & \countcell{.18}{l}{Motion blur} & \countcell{.10}{c}{7} & \countcell{.09}{c}{4} & \countcell{.09}{c}{3} & \countcell{.08}{c}{0}\\
\countcell{.13}{l}{} & \countcell{.18}{l}{Saturation} & \countcell{.10}{c}{7} & \countcell{.09}{c}{4} & \countcell{.09}{c}{3} & \countcell{.08}{c}{0}\\
\countcell{.13}{l}{} & \countcell{.18}{l}{Scan lines} & \countcell{.10}{c}{7} & \countcell{.09}{c}{4} & \countcell{.09}{c}{3} & \countcell{.08}{c}{0}\\
\countcell{.13}{l}{} & \countcell{.18}{l}{Turbulence} & \countcell{.10}{c}{7} & \countcell{.09}{c}{5} & \countcell{.09}{c}{1} & \countcell{.08}{c}{1}\\
\averagecell{.13}{l}{} & \averagecell{.18}{l}{Average} & \averagecell{.10}{c}{7.0} & \averagecell{.09}{c}{4.4} & \averagecell{.09}{c}{2.3} & \averagecell{.08}{c}{0.2}\\
\midrule
\countcell{.13}{l}{\textbf{CVBench}} & \countcell{.18}{l}{Dark} & \countcell{.10}{c}{7} & \countcell{.09}{c}{5} & \countcell{.09}{c}{1} & \countcell{.08}{c}{1}\\
\countcell{.13}{l}{} & \countcell{.18}{l}{Dirty lens} & \countcell{.10}{c}{7} & \countcell{.09}{c}{3} & \countcell{.09}{c}{4} & \countcell{.08}{c}{0}\\
\countcell{.13}{l}{} & \countcell{.18}{l}{Gaussian noise} & \countcell{.10}{c}{7} & \countcell{.09}{c}{3} & \countcell{.09}{c}{4} & \countcell{.08}{c}{0}\\
\countcell{.13}{l}{} & \countcell{.18}{l}{JPEG} & \countcell{.10}{c}{7} & \countcell{.09}{c}{5} & \countcell{.09}{c}{2} & \countcell{.08}{c}{0}\\
\countcell{.13}{l}{} & \countcell{.18}{l}{Lens blur} & \countcell{.10}{c}{7} & \countcell{.09}{c}{4} & \countcell{.09}{c}{3} & \countcell{.08}{c}{0}\\
\countcell{.13}{l}{} & \countcell{.18}{l}{Motion blur} & \countcell{.10}{c}{7} & \countcell{.09}{c}{4} & \countcell{.09}{c}{3} & \countcell{.08}{c}{0}\\
\countcell{.13}{l}{} & \countcell{.18}{l}{Saturation} & \countcell{.10}{c}{7} & \countcell{.09}{c}{5} & \countcell{.09}{c}{2} & \countcell{.08}{c}{0}\\
\countcell{.13}{l}{} & \countcell{.18}{l}{Scan lines} & \countcell{.10}{c}{7} & \countcell{.09}{c}{3} & \countcell{.09}{c}{3} & \countcell{.08}{c}{1}\\
\countcell{.13}{l}{} & \countcell{.18}{l}{Turbulence} & \countcell{.10}{c}{7} & \countcell{.09}{c}{2} & \countcell{.09}{c}{5} & \countcell{.08}{c}{0}\\
\averagecell{.13}{l}{} & \averagecell{.18}{l}{Average} & \averagecell{.10}{c}{7.0} & \averagecell{.09}{c}{3.8} & \averagecell{.09}{c}{3.0} & \averagecell{.08}{c}{0.2}\\
\midrule
\countcell{.13}{l}{\textbf{V*Bench}} & \countcell{.18}{l}{Dark} & \countcell{.10}{c}{7} & \countcell{.09}{c}{5} & \countcell{.09}{c}{2} & \countcell{.08}{c}{0}\\
\countcell{.13}{l}{} & \countcell{.18}{l}{Dirty lens} & \countcell{.10}{c}{7} & \countcell{.09}{c}{5} & \countcell{.09}{c}{2} & \countcell{.08}{c}{0}\\
\countcell{.13}{l}{} & \countcell{.18}{l}{Gaussian noise} & \countcell{.10}{c}{7} & \countcell{.09}{c}{5} & \countcell{.09}{c}{2} & \countcell{.08}{c}{0}\\
\countcell{.13}{l}{} & \countcell{.18}{l}{JPEG} & \countcell{.10}{c}{7} & \countcell{.09}{c}{3} & \countcell{.09}{c}{4} & \countcell{.08}{c}{0}\\
\countcell{.13}{l}{} & \countcell{.18}{l}{Lens blur} & \countcell{.10}{c}{7} & \countcell{.09}{c}{3} & \countcell{.09}{c}{4} & \countcell{.08}{c}{0}\\
\countcell{.13}{l}{} & \countcell{.18}{l}{Motion blur} & \countcell{.10}{c}{7} & \countcell{.09}{c}{3} & \countcell{.09}{c}{4} & \countcell{.08}{c}{0}\\
\countcell{.13}{l}{} & \countcell{.18}{l}{Saturation} & \countcell{.10}{c}{7} & \countcell{.09}{c}{3} & \countcell{.09}{c}{3} & \countcell{.08}{c}{1}\\
\countcell{.13}{l}{} & \countcell{.18}{l}{Scan lines} & \countcell{.10}{c}{7} & \countcell{.09}{c}{4} & \countcell{.09}{c}{3} & \countcell{.08}{c}{0}\\
\countcell{.13}{l}{} & \countcell{.18}{l}{Turbulence} & \countcell{.10}{c}{7} & \countcell{.09}{c}{4} & \countcell{.09}{c}{3} & \countcell{.08}{c}{0}\\
\averagecell{.13}{l}{} & \averagecell{.18}{l}{Average} & \averagecell{.10}{c}{7.0} & \averagecell{.09}{c}{3.9} & \averagecell{.09}{c}{3.0} & \averagecell{.08}{c}{0.1}\\
\midrule
\countcell{.13}{l}{\textbf{3DSRBench}} & \countcell{.18}{l}{Dark} & \countcell{.10}{c}{7} & \countcell{.09}{c}{4} & \countcell{.09}{c}{3} & \countcell{.08}{c}{0}\\
\countcell{.13}{l}{} & \countcell{.18}{l}{Dirty lens} & \countcell{.10}{c}{7} & \countcell{.09}{c}{5} & \countcell{.09}{c}{2} & \countcell{.08}{c}{0}\\
\countcell{.13}{l}{} & \countcell{.18}{l}{Gaussian noise} & \countcell{.10}{c}{7} & \countcell{.09}{c}{4} & \countcell{.09}{c}{3} & \countcell{.08}{c}{0}\\
\countcell{.13}{l}{} & \countcell{.18}{l}{JPEG} & \countcell{.10}{c}{7} & \countcell{.09}{c}{3} & \countcell{.09}{c}{4} & \countcell{.08}{c}{0}\\
\countcell{.13}{l}{} & \countcell{.18}{l}{Lens blur} & \countcell{.10}{c}{7} & \countcell{.09}{c}{4} & \countcell{.09}{c}{3} & \countcell{.08}{c}{0}\\
\countcell{.13}{l}{} & \countcell{.18}{l}{Motion blur} & \countcell{.10}{c}{7} & \countcell{.09}{c}{4} & \countcell{.09}{c}{3} & \countcell{.08}{c}{0}\\
\countcell{.13}{l}{} & \countcell{.18}{l}{Saturation} & \countcell{.10}{c}{7} & \countcell{.09}{c}{2} & \countcell{.09}{c}{5} & \countcell{.08}{c}{0}\\
\countcell{.13}{l}{} & \countcell{.18}{l}{Scan lines} & \countcell{.10}{c}{7} & \countcell{.09}{c}{6} & \countcell{.09}{c}{1} & \countcell{.08}{c}{0}\\
\countcell{.13}{l}{} & \countcell{.18}{l}{Turbulence} & \countcell{.10}{c}{7} & \countcell{.09}{c}{5} & \countcell{.09}{c}{2} & \countcell{.08}{c}{0}\\
\averagecell{.13}{l}{} & \averagecell{.18}{l}{Average} & \averagecell{.10}{c}{7.0} & \averagecell{.09}{c}{4.1} & \averagecell{.09}{c}{2.9} & \averagecell{.08}{c}{0.0}\\
\midrule
\countcell{.13}{l}{\textbf{All}} & \countcell{.18}{l}{Dark} & \countcell{.10}{c}{7} & \countcell{.09}{c}{5} & \countcell{.09}{c}{2} & \countcell{.08}{c}{0}\\
\countcell{.13}{l}{} & \countcell{.18}{l}{Dirty lens} & \countcell{.10}{c}{7} & \countcell{.09}{c}{5} & \countcell{.09}{c}{2} & \countcell{.08}{c}{0}\\
\countcell{.13}{l}{} & \countcell{.18}{l}{Gaussian noise} & \countcell{.10}{c}{7} & \countcell{.09}{c}{5} & \countcell{.09}{c}{2} & \countcell{.08}{c}{0}\\
\countcell{.13}{l}{} & \countcell{.18}{l}{JPEG} & \countcell{.10}{c}{7} & \countcell{.09}{c}{3} & \countcell{.09}{c}{4} & \countcell{.08}{c}{0}\\
\countcell{.13}{l}{} & \countcell{.18}{l}{Lens blur} & \countcell{.10}{c}{7} & \countcell{.09}{c}{5} & \countcell{.09}{c}{2} & \countcell{.08}{c}{0}\\
\countcell{.13}{l}{} & \countcell{.18}{l}{Motion blur} & \countcell{.10}{c}{7} & \countcell{.09}{c}{6} & \countcell{.09}{c}{1} & \countcell{.08}{c}{0}\\
\countcell{.13}{l}{} & \countcell{.18}{l}{Saturation} & \countcell{.10}{c}{7} & \countcell{.09}{c}{6} & \countcell{.09}{c}{1} & \countcell{.08}{c}{0}\\
\countcell{.13}{l}{} & \countcell{.18}{l}{Scan lines} & \countcell{.10}{c}{7} & \countcell{.09}{c}{4} & \countcell{.09}{c}{3} & \countcell{.08}{c}{0}\\
\countcell{.13}{l}{} & \countcell{.18}{l}{Turbulence} & \countcell{.10}{c}{7} & \countcell{.09}{c}{6} & \countcell{.09}{c}{1} & \countcell{.08}{c}{0}\\
\averagecell{.13}{l}{} & \averagecell{.18}{l}{Average} & \averagecell{.10}{c}{7.0} & \averagecell{.09}{c}{5.0} & \averagecell{.09}{c}{2.0} & \averagecell{.08}{c}{0.0}\\
\bottomrule\end{longtable}\endgroup
\clearpage
\begingroup\small
\renewcommand{\arraystretch}{0.92}
\definecolor{trendpositive}{RGB}{225,242,225}
\setlength{\tabcolsep}{0pt}
\setlength{\fboxsep}{0pt}
\newcommand{\trendcell}[1]{\makebox[0.10\textwidth][c]{\strut #1}}
\newcommand{\trendpositive}[1]{\colorbox{trendpositive}{\trendcell{#1}}}
\begin{longtable}{@{}lcccccc@{}}
\caption{\latestedit{Per-model change in Preservation from low to high severity (pp), using the Table 2 setup. All equally averages the five benchmarks. Light green marks positive values.}}\label{tab:per-model-severity-trend}\\
\toprule \makebox[0.19\textwidth][l]{Model} & \trendcell{MMVP} & \trendcell{BLINK} & \trendcell{CVBench} & \trendcell{V*Bench} & \trendcell{3DSRBench} & \trendcell{All}\\\midrule\endfirsthead
\toprule \makebox[0.19\textwidth][l]{Model} & \trendcell{MMVP} & \trendcell{BLINK} & \trendcell{CVBench} & \trendcell{V*Bench} & \trendcell{3DSRBench} & \trendcell{All}\\\midrule\endhead
Gemma 3 & \trendpositive{3.22} & \trendpositive{1.43} & \trendpositive{2.62} & \trendpositive{0.71} & \trendpositive{0.07} & \trendpositive{1.61}\\
InternVL3 & \trendpositive{1.44} & \trendpositive{0.11} & \trendcell{0.00} & \trendpositive{0.79} & \trendpositive{0.08} & \trendpositive{0.48}\\
Llama 3.2 & \trendpositive{3.82} & \trendcell{-0.79} & \trendcell{-2.58} & \trendpositive{2.46} & \trendpositive{1.83} & \trendpositive{0.95}\\
LLaVA 1.6 & \trendpositive{1.07} & \trendpositive{4.66} & \trendpositive{0.08} & \trendpositive{2.06} & \trendpositive{0.57} & \trendpositive{1.69}\\
Molmo & \trendpositive{2.07} & \trendcell{-0.74} & \trendpositive{4.44} & \trendpositive{0.56} & \trendcell{-0.04} & \trendpositive{1.26}\\
Qwen3 & \trendpositive{1.74} & \trendpositive{1.27} & \trendcell{-0.90} & \trendcell{-1.67} & \trendpositive{0.08} & \trendpositive{0.10}\\
Qwen3-Thinking & \trendpositive{0.11} & \trendcell{-0.42} & \trendcell{-0.12} & \trendcell{-1.98} & \trendcell{-0.36} & \trendcell{-0.55}\\
\bottomrule\end{longtable}\endgroup

\end{document}